\documentclass{article}

\usepackage{microtype}
\usepackage{graphicx}
\usepackage{subcaption}
\usepackage{booktabs}
\usepackage{multirow}
\usepackage[table]{xcolor}
\usepackage{pifont}

\usepackage{hyperref}

\usepackage{algorithm}
\usepackage{algorithmic}

\usepackage[preprint]{icml2027}

\usepackage{amsmath}
\usepackage{amssymb}
\usepackage{mathtools}
\usepackage{amsthm}
\usepackage{placeins}
\usepackage[capitalize,noabbrev]{cleveref}

\theoremstyle{plain}
\newtheorem{theorem}{Theorem}[section]
\newtheorem{proposition}[theorem]{Proposition}

\theoremstyle{definition}

\theoremstyle{remark}

\definecolor{oursrow}{HTML}{EDF3FA}
\definecolor{ablatrow}{HTML}{FAF0EB}
\definecolor{cmarkgreen}{HTML}{2F6B50}
\definecolor{xmarkred}{HTML}{BD4A16}
\newcommand{\cmark}{\textcolor{cmarkgreen}{\ding{51}}}
\newcommand{\xmark}{\textcolor{xmarkred}{\ding{55}}}
\DeclareMathOperator{\ReLU}{ReLU}
\DeclareMathOperator{\softplus}{softplus}
\DeclareMathOperator{\supp}{supp}
\DeclareMathOperator{\softmax}{softmax}

\icmltitlerunning{Delta-Softmax Attention}

\begin{document}

\twocolumn[
  \icmltitle{Delta-Softmax Attention: Unbounded Recall with Key-Selective Erasure and Constant-Memory Scaling}

  \icmlsetsymbol{equal}{*}

  \begin{icmlauthorlist}
    \icmlauthor{Ping Guo}{aff1}
    \icmlauthor{Tiantian Zhang}{aff1}
    \icmlauthor{Rui Zhang}{aff2}
    \icmlauthor{Xiaotian Song}{aff3}
    \icmlauthor{Xi Lin}{aff4}
    \icmlauthor{Mingxuan Yuan}{aff5}
  \end{icmlauthorlist}

  \icmlaffiliation{aff1}{Hong Kong Metropolitan University}
  \icmlaffiliation{aff2}{City University of Hong Kong}
  \icmlaffiliation{aff3}{Sichuan University}
  \icmlaffiliation{aff4}{Xi'an Jiaotong University}
  \icmlaffiliation{aff5}{Hong Kong Research Center, Huawei Technologies Ltd}
  \icmlcorrespondingauthor{Xi Lin}{xi.lin@xjtu.edu.cn}

  \icmlkeywords{Sequence Modeling, Attention Mechanism, State Space Models, Key-Selective Erasure, Constant-Memory Scaling, Test-Time Scaling}

  \makeatletter
  \ificmlshowauthors
    \vskip 0.07in
    \begin{center}
      {\small\textbf{Code:}~\href{https://github.com/pgg3/delta-softmax}{\texttt{github.com/pgg3/delta-softmax}} \quad\textbar\quad \textbf{Models:}~\href{https://huggingface.co/pgg3/Qwen3.5-9B-DeltaSoftmax}{\texttt{huggingface.co/pgg3/Qwen3.5-9B-DeltaSoftmax}}}
    \end{center}
    \vskip 0.08in
  \else
    \vskip 0.3in
  \fi
  \makeatother
]

\makeatletter
\ificmlshowauthors
  \g@addto@macro\icmlcorrespondingauthor@text{. First author: Ping Guo \textless{}pguo6680@gmail.com\textgreater{}}
\fi
\makeatother
\printAffiliationsAndNotice{}

\begin{abstract}
  Long-context reasoning must keep persistent facts accessible while discarding overwritten states and closed drafts.
  Yet append-only attention grows memory linearly, fixed-size recurrences hit a strict rank ceiling, and decaying attention weakens persistent facts.
  We present \textbf{Delta-Softmax Attention}, making full attention key-selectively erasable.
  A thresholded cosine kernel gives exponential interference-free capacity with exact zero decay on co-aged facts.
  Page-aligned erasure and Survival-Time RoPE convert training decay into physical page removal, unlocking $0.0\text{ B/tok}$ $3{:}1$ hybrids and doubling the test-time scaling log-slope in decoding cost.
  Delta-Softmax solves super-rank overwriting and preserves or lowers pretraining perplexity at reduced KV.
  On frozen Qwen3.5-9B ($+0.38\%$ parameters), Zero-LoRA and Reinforcement Learning for Selective Erasure (RLSE) beat full memory in a $2048\text{ MB}$ pool ($54.87\%$ vs.\ $53.28\%$ on LongBench v2) and shrink $256\text{K}$ state $12.0\times$ in a $640\text{ MB}$ attention pool at $0.0\text{ B/tok}$.
\end{abstract}

\section{Introduction}
\label{sec:intro}

\begin{figure*}[t]
  \centering
  \begin{subfigure}[b]{0.500\textwidth}
    \centering
    \includegraphics[width=\linewidth]{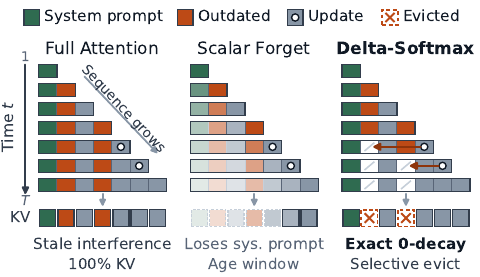}
    \caption{Selective erasure and state contraction}
    \label{fig:overview_a}
  \end{subfigure}
  \hfill
  \begin{subfigure}[b]{0.401\textwidth}
    \centering
    \includegraphics[width=\linewidth]{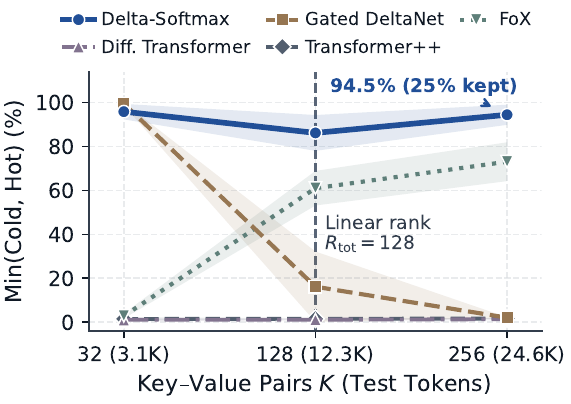}
    \caption{Co-aged overwriting ($8\times$ train length)}
    \label{fig:overview_b}
  \end{subfigure}
  \caption{\textbf{Delta-Softmax shifts full attention from append-only to erasable.} (a) Unlike append-only caching and scalar forgetting, Delta-Softmax drives outdated pages below threshold for physical removal while leaving persistent facts unchanged. (b) Across $3$ seeds at $8\times$ training length, it sustains $94.5\%$ $\min(\text{Cold}, \text{Hot})$ recall past rank $R_{\mathrm{tot}}$ while retaining $25.0\%$ of pages.}
  \label{fig:overview}
\end{figure*}

\begin{table*}[t]
  \caption{\textbf{Comparison of causal sequence architectures on recall, selective erasure, and state memory bounds.} Unbounded Recall tests retrieval beyond head rank ($N > d$; bounded by pool size), and Frozen Adaptation fixes backbone weights.}
  \label{tab:taxonomy}
  \begin{center}
    \begin{small}
      \setlength{\tabcolsep}{3.5pt}
      \resizebox{\textwidth}{!}{%
        \begin{tabular}{lcccccc}
          \toprule
          \textbf{Architecture}
            & \begin{tabular}[c]{@{}c@{}}\textbf{Unbounded}\\\textbf{Recall}\end{tabular}
            & \begin{tabular}[c]{@{}c@{}}\textbf{Selective}\\\textbf{Erasure}\end{tabular}
            & \begin{tabular}[c]{@{}c@{}}\textbf{Zero}\\\textbf{Cold Decay}\end{tabular}
            & \begin{tabular}[c]{@{}c@{}}\textbf{Physical}\\\textbf{$O(1)$ State}\end{tabular}
            & \begin{tabular}[c]{@{}c@{}}\textbf{Frozen}\\\textbf{Adaptation}\end{tabular}
            & \begin{tabular}[c]{@{}c@{}}\textbf{Attention}\\\textbf{Type}\end{tabular} \\
          \midrule
          Transformer~\citep{vaswani2017attention}             & \cmark              & \xmark                                  & \cmark                      & \xmark~($O(T)$)             & N/A                      & Full                       \\
          FoX~\citep{lin2025forgetting}                        & Decaying            & Time / SSM                              & \xmark~(co-aged decay)      & \xmark~($O(T)$)             & \xmark                   & Full                       \\
          Selective Attention~\citep{leviathan2025selective}   & Leaky               & Token cumsum                            & \xmark~($50\%$ leak)        & Fragmented                  & \xmark                   & Full                       \\
          Logit Gate~\citep{gu2026gating}                      & Top-$k$             & Static write-only                       & N/A~(write-only)            & \xmark~(token top-$k$)      & \cmark                   & Full                       \\
          Gated DeltaNet~\citep{yang2025gated}                 & Bounded ($\le d$)   & Key-wise ($\le d$)                      & Aliased ($N > d$)           & \cmark~(fixed $S_t$)        & \xmark                   & Linear                     \\
          \midrule
          \rowcolor{oursrow}
          \textbf{Delta-Softmax (Ours)}                 & \cmark              & \cmark~\textbf{(key-wise)}              & \cmark~\textbf{(exact 0.0)} & \cmark~\textbf{(0.0~B/tok)} & \cmark                   & \textbf{Full}              \\
          \rowcolor{oursrow}
          \textbf{Delta-Softmax-H (Ours)}               & \cmark              & \cmark~\textbf{(key-wise)}              & \cmark~\textbf{(exact 0.0)} & \cmark~\textbf{(0.0~B/tok)} & \cmark~\textbf{(0.38\%)} & \textbf{3:1 Linear + Full} \\
          \bottomrule
        \end{tabular}%
      }
    \end{small}
  \end{center}
\end{table*}

Long-sequence modeling requires both retaining persistent facts with exact recall~\citep{liu2024lost} and physically erasing outdated states~\citep{gers2000learning,graves2016hybrid}.
Document synthesis and software engineering demand exact retrieval across thousands of tokens~\citep{bai2025longbench2}.
Meanwhile, variable tracking~\citep{hsieh2024ruler} and multi-step reasoning continually overwrite intermediate bindings and close temporary drafts.
Retaining outdated states grows memory traffic linearly with sequence length and pollutes attention weights over surviving context.

Beyond append-only Transformers~\citep{vaswani2017attention}, prior architectures manage sequence memory through two main routes: linear recurrences and in-softmax decay or gating.
\emph{Linear recurrences} compress history into fixed-size state matrices via scalar decay or key-selective Delta-rule updates~\citep{gu2024mamba,yang2024parallelizing,yang2025gated}, while $3{:}1$ hybrids interleave full-attention layers to preserve exact recall~\citep{qiu2025gated,qwen2026qwen35}.
\emph{In-softmax decay and gating} instead keep token-level attention and adjust its logits directly.
Prior variants apply time decay~\citep{press2022train,lin2025forgetting,shin2026forget}, static write-time gates~\citep{lancucki2025dms,gu2026gating}, or cumulative pairwise drop penalties~\citep{anagnostidis2023dynamic,leviathan2025selective}.

However, neither route removes outdated states without hitting a rank ceiling or harming persistent facts.
First, fixed-size recurrences hit a strict rank ceiling once active facts exceed head dimension~\citep{arora2024zoology}, while $3{:}1$ hybrids still grow full-attention memory linearly.
Second, prior in-softmax rules lack zero-drift key erasure: time decay fades co-aged facts~\citep{lin2025forgetting}, and static write gates miss later overwrites~\citep{gu2026gating}.
Pairwise drop rules instead use unthresholded scores that accumulate drift on unrelated keys~\citep{leviathan2025selective}.

We introduce \textbf{Delta-Softmax Attention}, turning full attention from append-only to erasable while keeping exact recall beyond fixed-rank linear limits (\cref{tab:taxonomy}).
As shown in \cref{fig:overview}, Delta-Softmax physically removes outdated pages while leaving persistent facts unchanged, sustaining $O(1)$ memory whenever active facts stay bounded.
It supports native pretraining, and because zero erasure reduces to standard softmax, it adapts frozen models via Zero-LoRA and \textbf{Reinforcement Learning for Selective Erasure (RLSE)}.

Our main contributions are fourfold:
\begin{itemize}
  \item \textbf{Key-Selective Erasure.} Cosine thresholding gives exponential interference-free capacity with zero decay on co-aged facts (\cref{thm:capacity,prop:separability}).
  \item \textbf{Constant-Memory Scaling.} Page-aligned kernels ($B = 16$) and Survival-Time RoPE turn training decay into physical removal, enforcing $0.0\text{ B/tok}$ in $3{:}1$ hybrids and doubling the test-time scaling log-slope in decoding cost (\cref{thm:equivalence,prop:scaling}).
  \item \textbf{Zero-LoRA and RLSE.} Zero-LoRA adapts frozen models via budgeted on-policy self-distillation to learn selective erasure. RLSE then trains in-softmax write gates via eviction RL and teacher attention so one checkpoint serves any memory cap.
  \item \textbf{Pretraining and Frontier Validation.} Delta-Softmax solves super-rank overwriting and preserves or lowers perplexity at reduced KV. On frozen Qwen3.5-9B ($+0.38\%$ parameters), it beats full memory at $2048\text{ MB}$ ($54.87\%$ vs.\ $53.28\%$ on LongBench v2) and cuts $256\text{K}$ state $12.0\times$ in a $640\text{ MB}$ attention pool.
\end{itemize}

\section{Delta-Softmax Attention}
\label{sec:delta_softmax}
\label{sec:prelim}
\label{sec:method}

\begin{figure*}[t]
  \centering
  \begin{subfigure}[b]{0.580\textwidth}
    \centering
    \includegraphics[width=\linewidth]{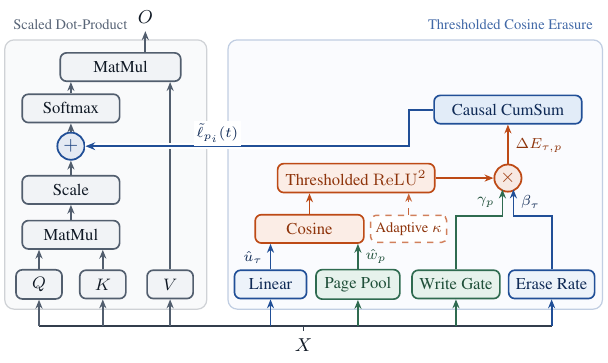}
    \caption{Delta-Softmax attention}
    \label{fig:architecture_a}
  \end{subfigure}
  \hfill
  \begin{subfigure}[b]{0.365\textwidth}
    \centering
    \includegraphics[width=\linewidth]{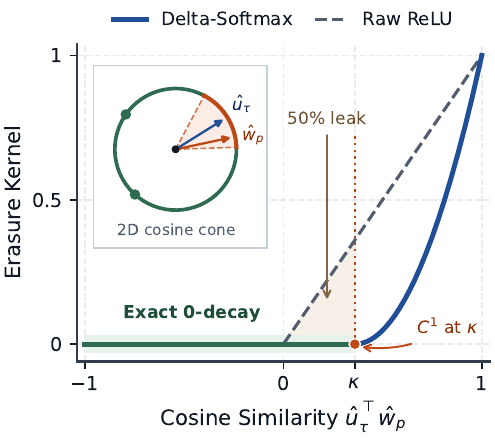}
    \caption{Thresholded cosine kernel}
    \label{fig:architecture_b}
  \end{subfigure}
  \caption{\textbf{Delta-Softmax Attention and thresholded cosine kernel.} (a) Learned token and page projections inject causal log-survival biases $\tilde{\ell}_{p_i}(t)$ into logits. (b) Unlike raw $\ReLU$, our thresholded $\ReLU^2$ kernel keeps exact zero decay on $[-1, \kappa]$ with $C^1$ onset.}
  \label{fig:architecture}
\end{figure*}

\subsection{Survival-Biased Attention and Erasure Kernel}
\label{sec:kernel}

Delta-Softmax adds a page-level log-survival bias directly to standard softmax attention (\cref{fig:architecture}):
\begin{equation}
  \label{eq:measure_attn}
  o_t = \sum_{i \in \mathcal{I}_t} \softmax_{i}\!\left(
  \frac{q_t^{\top} k_i}{\sqrt{d}} + \ell_{p_i}(t)
  \right) v_i.
\end{equation}
Here $q_t, k_i, v_i \in \mathbb{R}^d$ are query, key, and value vectors for active tokens $\mathcal{I}_t \subseteq \{1, \dots, t\}$ in length-$B$ pages ($p_i = \lceil i / B \rceil$) with per-KV-head log-survival bias $\ell_p(t) \le 0$ (head index $h$ omitted).
Like static logit gates~\citep{gu2026gating}, $\ell_p(t)$ acts inside the normalizer to redistribute suppressed mass, yet evolves over $t > pB$ to erase overwritten pages.

\paragraph{Thresholded Cosine Kernel.}
Learned projections into $\mathbb{R}^{d_e}$ map each token to a unit-norm erasure query $\hat{u}_\tau$ and each page to a unit-norm key $\hat{w}_p$.
Erasure activates only when their cosine similarity exceeds a margin $\kappa \in (0, 1)$ ($\hat{u}_\tau^\top \hat{w}_p > \kappa$).
Each completed page $p < \lceil t / B \rceil$ accumulates its log-survival bias $\tilde{\ell}_p(t)$ after its final token:
\begin{equation}
  \label{eq:cosine_kernel}
  \begin{aligned}
    \tilde{\ell}_p(t) & = -\sum_{\tau = pB + 1}^{t} \Delta E_{\tau,p} \le 0, \\
    \Delta E_{\tau,p} & = \beta_{\tau}\,\gamma_{p}\!\left(
    \frac{\ReLU\bigl(\hat{u}_{\tau}^\top \hat{w}_{p} - \kappa\bigr)}{1 - \kappa}
    \right)^{\!2},
  \end{aligned}
\end{equation}
where $\beta_\tau \ge 0$ is a learned erasure rate and $\gamma_p \in [0, 1)$ is a learned write gate.
Starting at $\tau = pB + 1$ preserves causality and leaves the current page untouched ($\tilde{\ell}_{\lceil t / B \rceil}(t) = 0$).
Thresholding at $\kappa$ guarantees exact zero decay ($\Delta E_{\tau,p} = 0$) whenever $\hat{u}_{\tau}^\top \hat{w}_{p} \le \kappa$, while squaring gives $C^1$-smooth gradients across the threshold $\kappa$.

\paragraph{Erasure Parameterization.}
All erasure components are lightweight projections of input states $x_t \in \mathbb{R}^D$ over page tokens $I_p = \{(p-1)B + 1, \dots, pB\}$:
\begin{equation}
  \label{eq:param}
  \begin{aligned}
    \hat{u}_t & = \mathrm{Norm}(W_E^q x_t),                                                              \\
    \hat{w}_p & = \mathrm{Norm}\!\bigl(\tfrac{1}{B}{\textstyle\sum_{j \in I_p}} W_E^k x_j\bigr),         \\
    \gamma_p  & = \tfrac{1}{B}{\textstyle\sum_{j \in I_p}} \tilde{\sigma}(w_\gamma^\top x_j + b_\gamma), \\
    \beta_t   & = g\,\softplus(w_\beta^\top x_t + b_\beta),
  \end{aligned}
\end{equation}
where $W_E^q, W_E^k \in \mathbb{R}^{d_e \times D}$ are polar-projected ($W W^\top \approx I_{d_e}$ via Newton--Schulz), $\mathrm{Norm}(z) = z / \|z\|_2$, and $\tilde{\sigma}$ is a rectified sigmoid clipped to zero below $\gamma_{\min}$.
The write gate $\gamma_p \in [0, 1)$ shields persistent facts ($\gamma_p \to 0$) while leaving drafts erasable ($\gamma_p \to 1$), and $\beta_t \ge 0$ (learnable scale $g > 0$) scales erasure strength (\cref{app:param_details}).

      \paragraph{Adaptive Margin.}
      A small fixed $\kappa$ decays unrelated pages, while a large one suppresses erasure and its gradients.
      We therefore bound each head's margin above a floor $\kappa^{\mathrm{adapt}}$.
      During training, each head tracks an exponential moving average $\kappa^{\mathrm{adapt}}$ of the $q$-th quantile ($q = 0.99$) of distant intra-document cosine similarities ($\tau - pB \ge \Delta_{\mathrm{nl}}$) and sets $\kappa = \kappa^{\mathrm{adapt}} + (1 - \kappa^{\mathrm{adapt}})\,\sigma(m)$ via a learnable scalar $m$.
      Both freeze at inference with zero overhead (\cref{app:adaptive_margin}).

      \subsection{Streaming Eviction and Bounded Memory}
      \label{sec:pool_scaling}

      \paragraph{Streaming Removal.}
      At inference (\emph{Hard Evict}), streaming decoding permanently evicts completed pages whose survival weight falls below $\varepsilon \in (0, 1)$ across all key--value heads, bounding output error by $O(\varepsilon)$ (\cref{thm:equivalence}).
      In \cref{eq:measure_attn}, each head scales page $p$ by the non-increasing weight $\exp(\tilde{\ell}_{h,p}(t)) \in (0, 1]$, so page $p$ cannot return above $\varepsilon$ once $\max_h \tilde{\ell}_{h,p}(t) < \ln \varepsilon$.
Removing such pages from $\mathcal{I}_t$ leaves the surviving completed pages:
\begin{equation}
  \label{eq:active_pages}
  \mathcal{A}_t = \bigl\{p < \lceil t / B \rceil : \max_h \tilde{\ell}_{h,p}(t) \ge \ln \varepsilon\bigr\}.
\end{equation}

\paragraph{Survival-Time RoPE.}
Extending cache reindexing~\citep{xiao2024efficient,yao2024sirllm,zhu2026rirope} to evicted pages, Survival-Time RoPE keeps phases contiguous.
Deleting pages under wall-clock RoPE~\citep{su2024roformer} leaves position gaps that push surviving anchors past the training horizon.
Indexing the $P_{\mathrm{act}} = |\mathcal{A}_t|$ surviving pages (\cref{eq:active_pages}) chronologically by $n \in \{0, \dots, P_{\mathrm{act}} - 1\}$ with offset $j \in \{0, \dots, B - 1\}$ assigns dense positions:
\begin{equation}
  \label{eq:surv_rope}
  t_{\mathrm{surv}}(n, j) = n B + j, \quad 0 \le n < P_{\mathrm{act}},\; 0 \le j < B,
\end{equation}
while queries advance from $P_{\mathrm{act}} B$, matching contiguous positions in pretraining (\cref{sec:train_infer}) and bounding rotary distances within $[0, (P_{\mathrm{act}} + 1)B - 1]$.

\paragraph{Constant-Memory Slot Pool.}
Inspired by paged KV-cache management~\citep{kwon2023efficient}, all $L_{\mathrm{full}}$ full-attention layers share one fixed pool of $C_{\mathrm{phys}}$ page slots to enforce a hard memory cap ($0.0\text{ B/tok}$; \cref{app:kernel_pool,prop:scaling}).
Whenever streaming removal evicts a page, its slot is recycled in $O(1)$ time.

\paragraph{Watermark Eviction.}
When surviving pages exceed $C_{\mathrm{phys}}$, a two-tier watermark rule frees slots from over-quota layers without growing memory.
First, it evicts partially erased pages from lowest to highest $\max_h \tilde{\ell}_{h,p}(t)$.
If more slots are needed, it evicts non-erased pages ($\max_h \tilde{\ell}_{h,p}(t) = 0$) by highest mean write gate $\bar{\gamma}_p = \frac{1}{H_k}\sum_{h=1}^{H_k} \gamma_{h,p}$, enforcing $O(1)$ memory while shielding low-$\bar{\gamma}_p$ anchors.

\subsection{Native Pretraining}
\label{sec:train_infer}

\paragraph{Pretraining Objective.}
Over a length-$T$ sequence, pretraining minimizes a three-term objective (\cref{app:train_objectives}):
\begin{equation}
  \label{eq:pretrain_loss}
  \mathcal{L}_{\mathrm{pre}} = \mathcal{L}_{\mathrm{CE}} + \lambda_{\mathrm{cold}}\,\mathcal{R}_{\mathrm{cold}} + \lambda_{\mathrm{budget}}\,\mathcal{L}_{\mathrm{budget}}.
\end{equation}
\begin{itemize}
  \item \textbf{Cross-entropy ($\mathcal{L}_{\mathrm{CE}}$).} Next-token cross-entropy drives selective erasure when outdated states hurt prediction.
  \item \textbf{Covariance whitening ($\mathcal{R}_{\mathrm{cold}}$).} Whitening penalizes $\|\mu\|_2^2 + \|\Sigma - \tfrac{1}{d_e} I_{d_e}\|_F^2$ on the empirical mean $\mu$ and second moment $\Sigma$ of $\hat{u}_t, \hat{w}_p$ so erasure vectors stay isotropic.
  \item \textbf{Sparsity budget ($\mathcal{L}_{\mathrm{budget}}$).} This penalty keeps each layer's smooth surviving-page fraction $\bar{r}_l \in (0, 1)$ below the target retention ceiling $r_{\mathrm{target}} \in [0, 1)$ via the hinge $\tfrac{1}{L_{\mathrm{full}}}\sum_{l=1}^{L_{\mathrm{full}}}\ReLU(\bar{r}_l - r_{\mathrm{target}})$, where $\bar{r}_l$ relaxes the share of completed pages with $\max_h \tilde{\ell}_{l,h,p}(T) \ge \ln \varepsilon$.
\end{itemize}

\paragraph{Pretraining Scheme.}
Pretraining pairs parallel \emph{Soft Read} ($\ell_p(t) = \tilde{\ell}_p(t)$, retaining all pages for smooth gradients) with a two-stage schedule on $\lambda_{\mathrm{budget}}$.
During the main phase, we keep $\lambda_{\mathrm{budget}} = 0$ and optimize $\mathcal{L}_{\mathrm{CE}} + \lambda_{\mathrm{cold}}\,\mathcal{R}_{\mathrm{cold}}$ while $\kappa^{\mathrm{adapt}}$ calibrates, avoiding premature pruning before erasure subspaces stabilize.
In the final learning-rate decay phase (\cref{app:pretrain_setup}), enabling $\lambda_{\mathrm{budget}} > 0$ drives active retention toward $r_{\mathrm{target}}$ and prunes redundant pages without degrading model quality.

\subsection{Zero-LoRA Adaptation of Frozen Models}
\label{sec:zero_lora}

\textbf{Zero-LoRA} adapts any frozen model containing standard softmax attention in two stages without updating backbone weights.
We attach lightweight erasure modules $\theta_E$ (\cref{eq:param}) to the $L_{\mathrm{full}}$ full-attention layers and use the full-memory model $\pi_{\mathrm{full}}$ as a frozen teacher.
Stage~1 learns selective self-erasure via budgeted self-distillation, and Stage~2 calibrates write gates for watermark eviction so one checkpoint serves any capacity $C_{\mathrm{phys}}$ (\cref{app:zero_lora_method}).

\paragraph{Stage-1 Self-Distillation.}
Stage 1 trains the erasure policy $\pi_{\theta_E}$ via on-policy self-distillation~\citep{agarwal2024onpolicy} against the frozen teacher $\pi_{\mathrm{full}}$ on student trajectories $y \sim \pi_{\theta_E}$ by minimizing:
\begin{equation}
  \label{eq:zero_lora_distill}
  \begin{aligned}
    \mathcal{L}_{\mathrm{OPD}} & = \mathbb{E}_{y \sim \pi_{\theta_E}}\!\left[
      \sum_{t=1}^{T} D_{\mathrm{KL}}\!\bigl(\pi_{\theta_E, t} \,\|\, \pi_{\mathrm{full}, t}\bigr)
    \right]                                                                                                                                               \\
                               & \quad + \lambda_{\mathrm{cold}}\,\mathcal{R}_{\mathrm{cold}} + \lambda_{\mathrm{budget}}\,\mathcal{L}_{\mathrm{budget}}.
  \end{aligned}
\end{equation}
Here $\mathcal{L}_{\mathrm{budget}}$ contracts state while distilling against $\pi_{\mathrm{full}}$ keeps needed pages and prevents constant-gate collapse~\citep{gu2026gating}, and $\mathcal{R}_{\mathrm{cold}}$ whitens the subspace.

\paragraph{Stage-2 RLSE.}
Stage 2 locks $(W_E^q, W_E^k)$ to preserve zero background decay and calibrates the write gate $\gamma_{h,p}$ and erasure rate $\beta_{h,t}$ (\cref{eq:param}) under congested pools via \textbf{Reinforcement Learning for Selective Erasure (RLSE)}, minimizing the loss as follows:
\begin{equation}
  \label{eq:stage2_ppo}
  \begin{aligned}
    \mathcal{L}_{\mathrm{RLSE}} & = -\mathbb{E}\bigl[J_{\mathrm{dual}}(\rho, \hat{A})\bigr]                                                             \\
                                & \quad + \beta_{\mathrm{KL}}\,D_{\mathrm{KL}}\bigl(\pi_{\mathrm{ev}} \,\|\, \pi_{\mathrm{ref}}\bigr) + \lambda_{\mathrm{attn}}\,\mathcal{L}_{\mathrm{attn}}.
  \end{aligned}
\end{equation}
Following eviction GRPO~\citep{shao2024deepseekmath,dong2026foresightkv}, we run $G$ streaming rollouts over each on-policy sequence under a page cap.
When active pages exceed the cap, $\pi_{\mathrm{ev}}$ samples pages to drop using erasure decay and $\gamma_{h,p}$.
Group-standardized advantages $\hat{A}$ reward rollouts preserving low-entropy teacher log-likelihoods under Dual-Clip PPO ($J_{\mathrm{dual}}$, \cref{app:zero_lora_method}) with ratio $\rho = \pi_{\mathrm{ev}} / \pi_{\mathrm{old}}$ and reset Stage-1 reference $\pi_{\mathrm{ref}}$.

Unlike external eviction rankers~\citep{dong2026foresightkv}, $\mathcal{L}_{\mathrm{attn}}$ co-optimizes dense page-level supervision directly on the in-softmax write gates $\gamma_{h,p}$ alongside eviction RL.
Using the full-memory teacher's answer-to-page attention over each trajectory, $\mathcal{L}_{\mathrm{attn}}$ lowers $\gamma_{h,p}$ on high-attention pages to protect them and raises $\gamma_{h,p}$ on ignored pages for early removal (full RLSE and $\mathcal{L}_{\mathrm{attn}}$ details in \cref{app:zero_lora_method}).

\subsection{Implementation}
\label{sec:systems_hybrid}

We achieve high training and inference efficiency through two implementation designs: fused page-level kernels and a $3{:}1$ hybrid architecture.

\paragraph{Page-Level Kernels.}
Fused page-level Triton kernels evaluate survival biases and attention without materializing $O(T^2)$ token masks (\cref{app:kernel_pagemass}).
Page-level aggregation cuts erasure inner-product cost by $B\times$, while SRAM prefix scans compute $\ell_{h,p}(t)$ and page-biased FlashAttention-2~\citep{dao2023flashattention2} adds $\ell_{h,\lceil i / B \rceil}(t)$ during tiled softmax.

% Placed on Page 4 so double-column Table 2 floats to the top of Page 5 alongside Section 4.1.
% AUTO-GENERATED BY scripts/build_paper_assets.py -- DO NOT HAND-EDIT
\begin{table*}[t]
  \caption{\textbf{Controlled synthetic mechanism benchmarks and zero-shot $8\times$ extrapolation ($3$-seed mean).} Models ($2$L, $D{=}128$, $d{=}32$, GDN rank $R_{\mathrm{tot}}{=}128$) evaluate Soft Read and Hard Evict from one checkpoint per seed ($42$--$44$). Kept (\%) is terminal retained pages ($\downarrow$); Scoped Scratchpad applies the soft budget tail (SDs and control analyses in \cref{app:synth_full}).}
  \label{tab:synthetic}
  \begin{center}
    \begin{small}
      \setlength{\tabcolsep}{1.3pt}
      \resizebox{\textwidth}{!}{%
      \begin{tabular}{lccccccccccc}
        \toprule
        & \multicolumn{3}{c}{\textbf{MQAR-Overwrite ($K=32$)}} & \multicolumn{5}{c}{\textbf{MQAR-Overwrite ($K=256=2R_{\mathrm{tot}}$)}} & \multicolumn{3}{c}{\textbf{Scoped Scratchpad}} \\
        \cmidrule(lr){2-4} \cmidrule(lr){5-9} \cmidrule(l){10-12}
        & \textbf{0.4K ($1\times$)} & \multicolumn{2}{c}{\textbf{3.1K ($8\times$)}} & \textbf{3.1K ($1\times$)} & \multicolumn{2}{c}{\textbf{12.3K ($4\times$)}} & \multicolumn{2}{c}{\textbf{24.6K ($8\times$)}} & \textbf{$1\times$} & \multicolumn{2}{c}{\textbf{$4\times$}} \\
        \cmidrule(lr){2-2} \cmidrule(lr){3-4} \cmidrule(lr){5-5} \cmidrule(lr){6-7} \cmidrule(lr){8-9} \cmidrule(lr){10-10} \cmidrule(l){11-12}
        \textbf{Model} & \textbf{Cold/Hot} & \textbf{Overall} & \textbf{Kept (\%)} & \textbf{Cold/Hot} & \textbf{Overall} & \textbf{Kept (\%)} & \textbf{Cold/Hot} & \textbf{Kept (\%)} & \textbf{Acc.} & \textbf{Acc.} & \textbf{Kept (\%)} \\
        \midrule
        Transformer++ & \textbf{100.0/100.0} & 8.0 & 100.0 & \textbf{100.0/100.0} & 1.9 & 100.0 & 1.8/2.8 & 100.0 & \textbf{100.0} & 65.9 & 100.0 \\
        Transformer++ (NoPE) & 41.4/26.9 & 11.0 & 100.0 & 10.2/3.9 & 5.3 & 100.0 & 8.2/1.2 & 100.0 & 70.0 & 5.7 & 100.0 \\
        FoX & \textbf{100.0/100.0} & 51.4 & 100.0 & 100.0/99.9 & \textbf{99.8} & 100.0 & 73.1/100.0 & 100.0 & \textbf{100.0} & 95.2 & 100.0 \\
        Differential Transformer & 46.0/70.9 & 10.2 & 100.0 & 35.1/54.5 & 1.5 & 100.0 & 1.6/1.5 & 100.0 & \textbf{100.0} & 46.1 & 100.0 \\
        Gated DeltaNet & \textbf{100.0/100.0} & \textbf{99.8} & Linear & 79.8/71.0 & 46.5 & Linear & 2.1/85.2 & Linear & \textbf{100.0} & \textbf{100.0} & Linear \\
        \midrule
        \rowcolor{ablatrow}
        Delta-Softmax ($\kappa \equiv 0$, Hard) & 68.2/69.9 & 53.7 & 14.0 & 67.7/67.8 & 67.0 & 12.7 & 51.7/67.8 & 7.2 & 100.0 & 98.2 & 14.2 \\
        \rowcolor{oursrow}
        Delta-Softmax (Soft Read) & \textbf{100.0/100.0} & 97.7 & 100.0 & \textbf{100.0/100.0} & 99.7 & 100.0 & \textbf{94.5/99.6} & 100.0 & \textbf{100.0} & 99.2 & 100.0 \\
        \rowcolor{oursrow}
        \textbf{Delta-Softmax (Hard Evict)} & \textbf{100.0/100.0} & 97.8 & \textbf{13.8} & \textbf{100.0/100.0} & 99.7 & \textbf{29.2} & \textbf{94.5/99.6} & \textbf{25.0} & \textbf{100.0} & 99.2 & \textbf{54.4} \\
        \bottomrule
      \end{tabular}%
      }
    \end{small}
  \end{center}
\end{table*}

\paragraph{Hybrid Architecture.}
Following Qwen3.5~\citep{qiu2025gated,qwen2026qwen35}, \textbf{Delta-Softmax-H} interleaves three Gated DeltaNet~\citep{yang2025gated} layers with one Delta-Softmax layer, making the full hybrid constant-memory (\cref{app:limitations}).

\section{Theoretical Analysis}
\label{sec:theory}
\label{sec:theory_capacity}

We establish three formal results for Delta-Softmax (proofs in \cref{app:proofs}): exponential interference-free erasure capacity (\cref{thm:capacity,prop:separability}), streaming threshold-eviction error bounds (\cref{thm:equivalence}), and doubled test-time scaling log-slope in decoding cost (\cref{prop:scaling}).

\paragraph{Erasure Capacity.}
A cosine margin $\kappa > 0$ on unit keys raises interference-free erasure capacity from linear to exponential in $d_e$~\citep{hu2024spherical}, generalizing scalar forgetting while separating co-aged hot and cold keys.

\begin{theorem}[Exponential Capacity vs.\ Linear Bounds]
  \label{thm:capacity}
  Nonnegative bilinear kernels $\tilde{q}^\top \tilde{k}$ on $\mathbb{R}_{\ge 0}^r$ admit at most $r$ interference-free channels ($\tilde{q}_a^\top \tilde{k}_a > 0$; $\tilde{q}_a^\top \tilde{k}_b = 0$, $a \neq b$), and symmetric $\ReLU(\hat{w}_a^\top \hat{w}_b)$ on $\mathbb{S}^{d_e - 1}$ admits at most $2 d_e$.
  Conversely, \cref{eq:cosine_kernel} on $\mathbb{S}^{d_e - 1}$ ($\kappa \in (0, 1)$) admits $N \ge \exp(\frac{1}{4} d_e \kappa^2)$ page keys where $\hat{u}_\tau = \hat{w}_a$ ($\beta_\tau, \gamma_a > 0$) gives $\Delta E_{\tau, a} = \beta_\tau \gamma_a > 0$ and $\Delta E_{\tau, b} = 0$ ($\forall b \neq a$).
\end{theorem}

\begin{proposition}[FoX Inclusion and Co-Aged Separability]
  \label[proposition]{prop:separability}
  Setting $B = 1$ with matched head gates ($\hat{u}_{\tau} = \hat{w}_{i} = \mathbf{e}_1$, $\beta_{\tau} = -\log f_\tau$) recovers FoX~\citep{lin2025forgetting} from \cref{eq:cosine_kernel} as $\gamma_{i} \to 1^-$ for any $\kappa \in (0, 1)$.
  Under scalar gates $f_\tau \in (0, 1]$, entries at $t_1 \le t_2$ satisfy $\tilde{\ell}_{t_2}(T) - \tilde{\ell}_{t_1}(T) = -\sum_{\tau = t_1 + 1}^{t_2} \log f_\tau \ge 0$ ($\forall T \ge t_2$). Conversely, \cref{eq:cosine_kernel} admits keys ($\hat{w}_{\mathrm{hot}}^\top \hat{w}_{\mathrm{cold}} \le \kappa$) and $K$-overwrite streams ($\hat{u}_\tau^\top \hat{w}_{\mathrm{cold}} \le \kappa$ for $\tau > p_{\mathrm{cold}} B$; $\beta_{\tau_m} \ge \beta_{\min} > 0$; $\gamma_{\mathrm{hot}} > 0$) with $\tilde{\ell}_{\mathrm{cold}}(T) = 0$ and $\tilde{\ell}_{\mathrm{hot}}(T) \le -K \beta_{\min} \gamma_{\mathrm{hot}} \to -\infty$ as $K \to \infty$.
\end{proposition}

\paragraph{Streaming Equivalence.}
Page-level scans map soft decay to threshold removal at $O(\varepsilon)$ error (watermark eviction and reindexing trade this bound for $O(1)$ memory).

\begin{theorem}[Streaming Equivalence and Error Bound]
  \label{thm:equivalence}
  Training-time prefix scans of $\tilde{\ell}_{h,p}(t)$ match incremental streaming updates up to floating-point associativity.
  Without watermark eviction under matched rotary phases, removing completed pages once $\max_h \tilde{\ell}_{h,p}(t) < \ln \varepsilon$ is irreversible and keeps active KV memory and per-step compute in $O(P_{\mathrm{act}}(t) + 1)$ pages.
  At fixed horizon $t$, this removal bounds single-layer output error by $O(\varepsilon)$ as $\varepsilon \to 0$.
\end{theorem}

\paragraph{Test-Time Scaling.}
Recurrences and sliding windows also keep $O(T)$ traffic~\citep{sadhukhan2025kinetics}, yet lose accuracy past rank or window limits; keeping exact recall in $C_{\max}$ slots (\cref{app:limitations}) doubles the cost log-slope.

\begin{proposition}[Test-Time Compute Scaling with Bounded State]
  \label[proposition]{prop:scaling}
  Suppose append-only and bounded-state decoding share reasoning error $e(T) \propto T^{-\beta_{\mathrm{reason}}}$ ($\beta_{\mathrm{reason}} > 0$) when task-sufficient state fits in $C_{\max} = O(1)$ slots.
  Let $F(T)$ denote cumulative decoding HBM traffic over $T$ generated tokens with per-token weight traffic $C_{\mathrm{weight}}$ and per-slot state traffic $C_{\mathrm{slot}}$.
  Append-only attention incurs $F_{\mathrm{TF}}(T) = C_{\mathrm{weight}} T + \frac{1}{2} C_{\mathrm{slot}} T(T + 1)$ and slows to asymptotic log-scaling slope $-\frac{\log e_{\mathrm{TF}}(F)}{\log F} \to \frac{1}{2}\beta_{\mathrm{reason}}$ for $T \gg 2 C_{\mathrm{weight}} / C_{\mathrm{slot}}$ before memory exhaustion, whereas bounding $|S_{\mathrm{alive}}(t)| \le C_{\max}$ keeps $F_{\mathrm{DS}}(T) = \Theta(T)$ and preserves asymptotic log-scaling slope $-\frac{\log e_{\mathrm{DS}}(F)}{\log F} \to \beta_{\mathrm{reason}}$.
\end{proposition}

\section{Experiments}
\label{sec:experiments}

We evaluate Delta-Softmax on synthetic benchmarks (\cref{sec:exp_synthetic}), $125\text{M}$--$345\text{M}$ pretraining (\cref{sec:exp_granularity}), and frozen Qwen3.5-9B (\cref{sec:exp_ckv9b}) with ablations and gate analysis (\cref{sec:exp_ablations}).
External baselines use official code; $9\text{B}$ suites run BF16 EvalScope~\texttt{1.15.1} or \texttt{lm-eval}~\texttt{0.4.13} (RULER) with JSON-built tables.

\subsection{Synthetic Formal Languages and $8\times$ Extrapolation}
\label{sec:exp_synthetic}

% Placed on Page 5 so double-column Tables 3 and 4 float together to the top of Page 6 alongside Section 4.2.
% AUTO-GENERATED BY scripts/build_paper_assets.py -- DO NOT HAND-EDIT
\begin{table*}[t]
  \caption{\textbf{Native $125\text{M}$-scale pretraining on FineWeb-Edu ($4\text{K}$, $D_{\mathrm{ff}}{=}2{,}048$, Mistral $32\text{K}$).} Ours reports \textbf{Soft/Hard} PPL and BPB ($\varepsilon{=}0.01$) from one checkpoint; KV Mem.\ is terminal packed $4\text{K}$ KV vs.\ Transformer++ (\cref{app:iso_param}), and Training ($4\text{K}$) profiles an idle NVIDIA A800-80GB.}
  \label{tab:ablation_evict}
  \begin{center}
    \begin{small}
      \setlength{\tabcolsep}{5.0pt}
      \begin{tabular}{lcccccc}
        \toprule
        & & \multicolumn{3}{c}{\textbf{Evaluation ($4\text{K}$)}} & \multicolumn{2}{c}{\textbf{Training ($4\text{K}$)}} \\
        \cmidrule(lr){3-5} \cmidrule(l){6-7}
        \textbf{Method} & \textbf{Params} & \textbf{Valid PPL$\downarrow$} & \textbf{Valid BPB$\downarrow$} & \textbf{KV Mem.$\downarrow$} & \textbf{Peak Mem.\ (GiB)$\downarrow$} & \textbf{K tok/s$\uparrow$} \\
        \midrule
        Transformer++ (FlashAttention-2) & 124.7M & 19.80 & 0.994 & 100.0\% & 16.0 & \textbf{173.0} \\
        Gated DeltaNet & 143.7M & 18.57 & 0.973 & Linear & 16.9 & 144.7 \\
        Gated DeltaNet-H (3:1) & 139.0M & 18.54 & \textbf{0.972} & 25.0\% & \textbf{15.7} & 146.8 \\
        \midrule
        \rowcolor{oursrow}
        \textbf{Delta-Softmax (Ours, {\boldmath$B{=}1$})} & 129.5M & 19.77/19.77 & 0.994/0.994 & 72.8\% & 44.0 & 51.8 \\
        \rowcolor{oursrow}
        \textbf{Delta-Softmax (Ours, {\boldmath$B{=}16$})} & 129.5M & 20.14/20.14 & 1.000/1.000 & 46.7\% & 17.3 & 80.9 \\
        \rowcolor{oursrow}
        \textbf{Delta-Softmax-H (Ours, 3:1, {\boldmath$B{=}16$})} & 140.2M & \textbf{18.51/18.51} & \textbf{0.972/0.972} & \textbf{10.5\%} & 17.0 & 123.4 \\
        \bottomrule
      \end{tabular}
    \end{small}
  \end{center}
\end{table*}

% AUTO-GENERATED BY scripts/build_paper_assets.py -- DO NOT HAND-EDIT
\begin{table*}[t]
  \caption{\textbf{Matched-backbone $345\text{M}$-scale pretraining on FineWeb-Edu ($24$L, $D = 1{,}024$, $D_{\mathrm{ff}} = 2{,}816$, $7.52\text{B}$ Mistral $32\text{K}$ tokens at $4\text{K}$).} Ours reports \textbf{Soft/Hard} ($\varepsilon = 0.01$, $B = 16$) from one checkpoint; PG19 uses the $100$-book official test split, and KV Mem.\ is terminal packed $4\text{K}$ KV vs.\ Transformer++ (BPB and subtasks in \cref{app:345m_breakdown}).}
  \label{tab:matched_345m}
  \begin{center}
    \begin{small}
      \setlength{\tabcolsep}{2.1pt}
      \resizebox{\textwidth}{!}{%
      \begin{tabular}{lcccccccccc}
        \toprule
        & & \multicolumn{2}{c}{\textbf{FineWeb ($4\text{K}$)}} & \multicolumn{3}{c}{\textbf{Downstream LM \& Zero-Shot}} & \multicolumn{2}{c}{\textbf{PG19 Test PPL ($\downarrow$)}} & \multicolumn{2}{c}{\textbf{RULER (\%, $\uparrow$)}} \\
        \cmidrule(lr){3-4} \cmidrule(lr){5-7} \cmidrule(lr){8-9} \cmidrule(l){10-11}
        \textbf{Method} & \textbf{Params} & \textbf{Valid PPL$\downarrow$} & \textbf{KV Mem.$\downarrow$} & \textbf{Wiki.\ PPL$\downarrow$} & \textbf{LMB.\ PPL$\downarrow$} & \textbf{8-Task Acc.$\uparrow$} & \textbf{4K} & \textbf{16K ($4\times$)} & \textbf{S-NIAH 16K} & \textbf{MK-NIAH 8K} \\
        \midrule
        Transformer++ & 336.1M & 13.05 & 100.0\% & 31.54 & 59.68 & 44.7 & 22.45 & 46.62 & 0.0 & 2.0 \\
        Gated DeltaNet & 424.8M & 12.53 & Linear & 29.49 & 45.42 & \textbf{45.6} & \textbf{20.14} & \textbf{19.85} & \textbf{14.6} & 13.0 \\
        Gated DeltaNet-H (3:1) & 402.6M & 12.50 & 25.0\% & 29.44 & \textbf{37.65} & 44.5 & 20.66 & 21.17 & 4.7 & 10.4 \\
        \midrule
        \rowcolor{oursrow}
        \textbf{Delta-Softmax (Ours)} & 348.9M & 13.16/13.16 & 49.2\% & 31.20/31.19 & 54.74/54.80 & 44.7/44.7 & 21.49/21.58 & 27.22/23.74 & 0.2/0.5 & 9.4/11.6 \\
        \rowcolor{oursrow}
        \textbf{Delta-Softmax-H (Ours, 3:1)} & 405.8M & \textbf{12.45/12.45} & \textbf{11.9\%} & \textbf{29.20/29.13} & 47.56/47.58 & \textbf{45.6/45.6} & 22.14/22.07 & 22.70/22.62 & 5.2/5.0 & \textbf{13.4/13.2} \\
        \bottomrule
      \end{tabular}%
      }
    \end{small}
  \end{center}
\end{table*}

\paragraph{Benchmark Setup.}
Following Zoology~\citep{arora2024zoology}, we evaluate two tasks across three fixed seeds ($42$--$44$; \cref{app:synth_setup}) trained at $1\times$ length and tested zero-shot up to $8\times$ (\cref{tab:synthetic}).
\emph{MQAR-Overwrite} pairs persistent cold keys with co-aged hot keys reassigned across $K \in \{32, 128, 256\}$ keys, while \emph{Scoped Scratchpad} interleaves committed and aborted four-token update clauses.

\paragraph{MQAR-Overwrite.}
Delta-Softmax uniquely solves sub-rank and super-rank co-aged overwriting at $8\times$ extrapolation while discarding outdated pages (\cref{tab:synthetic}).
Prior baselines fail in two ways.
First, append-only and age-decay attention either break past $1\times$ (RoPE and NoPE) or fade cold keys (FoX cold recall falls to $2.9\%$ at $K{=}32$ in \cref{fig:overview_b} and $73.1\%$ at $K{=}256$).
Second, fixed-rank Gated DeltaNet solves $K{=}32$ ($99.8\%$) yet collapses to $2.1\%$ cold recall at $K{=}256$.
By contrast, Hard Evict Delta-Softmax holds $97.8\%$ at $K{=}32$ ($13.8\%$ kept) and $94.5\%/99.6\%$ cold/hot recall at $K{=}256$ ($25.0\%$ kept), whereas $\kappa \equiv 0$ drops to $51.4\%$--$59.8\%$ overall (\cref{app:synth_full}).

\paragraph{Scoped Scratchpad.}
Delta-Softmax physically discards aborted clauses with minimal loss at $4\times$ extrapolation (\cref{tab:synthetic}).
RoPE and NoPE fall below $66\%$.
FoX reaches $95.2\%$ yet retains all clauses, whereas Gated DeltaNet solves this sub-rank task ($100.0\%$).
With the budget tail, Delta-Softmax holds $99.2\%$ in Soft Read and Hard Evict.
It retains $54.4\%$ of clauses and mainly drops aborted drafts (\cref{app:synth_full}).

\subsection{Native Pretraining at 125M--345M Scale}
\label{sec:exp_granularity}

\paragraph{Experimental Setup.}
Matched-backbone models train on identical FineWeb-Edu~\citep{penedo2024fineweb} $4\text{K}$ streams ($2.15\text{B}$ tokens at $125\text{M}$; $7.52\text{B}$ at $345\text{M}$) and validate on an unseen shard ($512 \times 4\text{K}$ sequences; \cref{app:pretrain_setup}).
PG19 test~\citep{rae2020compressive} ($100$ books; $11.13\text{M}$ tokens), two LM and eight zero-shot tasks, and $345\text{M}$ RULER~\citep{hsieh2024ruler} (S-NIAH 1--3 and MK-NIAH-1; $500$ prompts per subtask and length) run on full official splits.

\paragraph{Overall Results.}
Across $125\text{M}$ and $345\text{M}$ pretraining, Delta-Softmax preserves Transformer++ quality at half the packed KV, while Delta-Softmax-H delivers the best perplexity and zero-shot accuracy (\cref{tab:ablation_evict,tab:matched_345m}).
At $B{=}16$, Delta-Softmax nearly matches Transformer++ on FineWeb-Edu while improving downstream LM and halving $16\text{K}$ PG19 PPL ($23.74$ vs.\ $46.62$).
Among $3{:}1$ hybrids (\cref{app:iso_param}), Delta-Softmax-H halves Gated DeltaNet-H KV ($10.5\%$--$11.9\%$ vs.\ $25.0\%$) with lower FineWeb PPL at both scales and higher $345\text{M}$ zero-shot accuracy ($45.6\%$ vs.\ $44.5\%$).
During pretraining, erasure concentrates at document boundaries (\cref{app:limitations}), trimming pure packed KV to $46.7\%$--$49.2\%$ vs.\ $83.3\%$--$90.7\%$ on single documents.

% Placed on Page 6 so Figure 3 and Table 5 float together to the top of Page 7 alongside Section 4.3.
\begin{figure*}[t]
  \centering
  \includegraphics[width=0.98\textwidth]{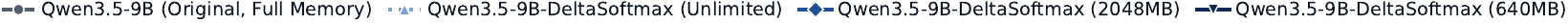}\\[1pt]
  \begin{subfigure}[b]{0.322\textwidth}
    \centering
    \includegraphics[width=\linewidth]{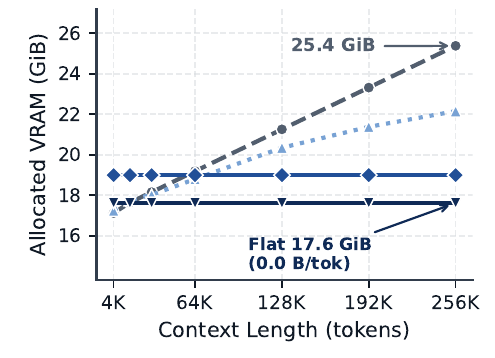}
    \caption{Allocated GPU VRAM}
    \label{fig:ckv9b_262k_vram}
  \end{subfigure}
  \hfill
  \begin{subfigure}[b]{0.322\textwidth}
    \centering
    \includegraphics[width=\linewidth]{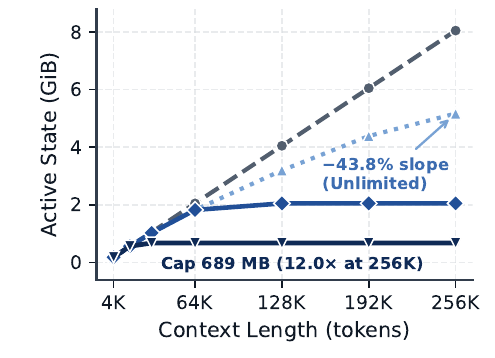}
    \caption{Active sequence state}
    \label{fig:ckv9b_262k_state}
  \end{subfigure}
  \hfill
  \begin{subfigure}[b]{0.322\textwidth}
    \centering
    \includegraphics[width=\linewidth]{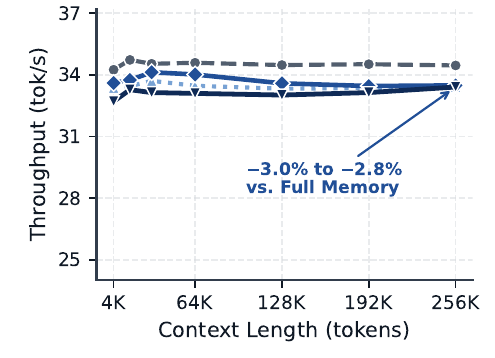}
    \caption{Decode throughput (BF16)}
    \label{fig:ckv9b_262k_decode}
  \end{subfigure}
  \caption{\textbf{Constant-memory scaling of Qwen3.5-9B-DeltaSoftmax over $4\text{K}$--$256\text{K}$ ($262{,}144$) synthetic random tokens on a single A800-80GB (shared paged BF16 engine).} (a) Static pools hold VRAM flat as full memory grows linearly. (b) Uncapped erasure reduces state growth while static pools enforce a fixed ceiling. (c) All erasure modes sustain flat decode speed near full memory.}
  \label{fig:ckv9b_262k}
\end{figure*}

% AUTO-GENERATED BY scripts/build_paper_assets.py -- DO NOT HAND-EDIT
\begin{table*}[t]
  \caption{\textbf{Frontier-scale validation of Qwen3.5-9B-DeltaSoftmax ($100\%$ frozen backbone, $0.38\%$ erasure parameters).} (a) Official EvalScope suites, where full-memory $8$-layer attention KV stays under $1{,}032\text{ MB}$ on GPQA-D/IFEval/IFBench and reaches $2{,}069\text{ MB}$ on $64\text{K}$ HMMT. (b) LongBench v2 ($503$ items; $32\text{K}$ CoT; mean $93.4\text{K}$ / max $160.8\text{K}$ tokens), where fixed caps hold $0.0\text{ B/tok}$ and Peak is $8$-layer attention KV (no GDN; $+3.2\%$ erasure metadata for DeltaSoftmax).}
  \label{tab:ckv9b_main}
  \begin{center}
    \begin{small}
      \renewcommand{\arraystretch}{1.08}
      \sbox0{\setlength{\tabcolsep}{0pt}\begin{tabular}{@{}>{\kern4.5pt}lcccccc<{\kern4.5pt}@{}}
        \textbf{(a) Official EvalScope Suite} & \multicolumn{5}{c}{\textbf{Reasoning \& Instruction Benchmarks (\%, $\uparrow$)}} & \textbf{Summary} \\
        \textbf{Model Configuration} & \textbf{GPQA-D} & \textbf{HMMT Feb25} & \textbf{HMMT Nov25} & \textbf{IFEval} & \textbf{IFBench} & \textbf{5-Task Avg.} \\
        Qwen3.5-9B (Original, Full Memory) & 81.82 & 73.33 & \textbf{80.00} & \textbf{91.50} & 61.33 & 77.60 \\
        \midrule
        \rowcolor{oursrow}
        \textbf{Qwen3.5-9B-DeltaSoftmax (Unlimited)} & \textbf{82.32} & \textbf{83.33} & \textbf{80.00} & 91.31 & 63.67 & \textbf{80.13} \\
        \rowcolor{oursrow}
        \textbf{Qwen3.5-9B-DeltaSoftmax (2048MB)} & \textbf{82.32} & 80.00 & 76.67 & 91.31 & \textbf{64.00} & 78.86 \\
      \end{tabular}}%
      \setlength{\tabcolsep}{\dimexpr(\textwidth-\wd0)/12\relax}%
      \begin{tabular}{@{}>{\kern4.5pt}lcccccc<{\kern4.5pt}@{}}
        \toprule
        \textbf{(a) Official EvalScope Suite} & \multicolumn{5}{c}{\textbf{Reasoning \& Instruction Benchmarks (\%, $\uparrow$)}} & \textbf{Summary} \\
        \cmidrule(r){1-1} \cmidrule(lr){2-6} \cmidrule(l){7-7}
        \textbf{Model Configuration} & \textbf{GPQA-D} & \textbf{HMMT Feb25} & \textbf{HMMT Nov25} & \textbf{IFEval} & \textbf{IFBench} & \textbf{5-Task Avg.} \\
        \midrule
        Qwen3.5-9B (Original, Full Memory) & 81.82 & 73.33 & \textbf{80.00} & \textbf{91.50} & 61.33 & 77.60 \\
        \midrule
        \rowcolor{oursrow}
        \textbf{Qwen3.5-9B-DeltaSoftmax (Unlimited)} & \textbf{82.32} & \textbf{83.33} & \textbf{80.00} & 91.31 & 63.67 & \textbf{80.13} \\
        \rowcolor{oursrow}
        \textbf{Qwen3.5-9B-DeltaSoftmax (2048MB)} & \textbf{82.32} & 80.00 & 76.67 & 91.31 & \textbf{64.00} & 78.86 \\
        \bottomrule
      \end{tabular}\\[5.5pt]
      \sbox0{\setlength{\tabcolsep}{0pt}\begin{tabular}{@{}>{\kern4.5pt}llccccc<{\kern4.5pt}@{}}
        \textbf{(b) LongBench v2 Suite} & \multicolumn{2}{c}{\textbf{Attention State Memory}} & \multicolumn{4}{c}{\textbf{Congested Long-Context Accuracy (\%, $\uparrow$)}} \\
        \textbf{Model Configuration} & \textbf{Pool Cap} & \textbf{Peak (Mean/Max)} & \textbf{Short (180)} & \textbf{Med.\ (215)} & \textbf{Long (108)} & \textbf{Overall (503)} \\
        Qwen3.5-9B (Original, Full Memory) & Unbounded & $2{,}918 / 5{,}024\text{ MB}$ & 61.11 & 49.77 & 47.22 & 53.28 \\
        Qwen3.5-9B (StreamingLLM, 640MB) & 640 MB & $638 / 640\text{ MB}$ & 49.44 & 30.70 & 37.04 & 38.77 \\
        \midrule
        \rowcolor{oursrow}
        \textbf{Qwen3.5-9B-DeltaSoftmax (Unlimited)} & Unlimited & $3{,}003 / 5{,}183\text{ MB}$ & 61.67 & \textbf{53.95} & 48.15 & \textbf{55.47} \\
        \rowcolor{oursrow}
        \textbf{Qwen3.5-9B-DeltaSoftmax (2048MB)} & 2048 MB & $1{,}745 / 2{,}048\text{ MB}$ & \textbf{62.22} & 51.63 & \textbf{49.07} & 54.87 \\
        \rowcolor{oursrow}
        \textbf{Qwen3.5-9B-DeltaSoftmax (640MB)} & 640 MB & $638 / 640\text{ MB}$ & 61.67 & 36.28 & 43.52 & 46.92 \\
      \end{tabular}}%
      \setlength{\tabcolsep}{\dimexpr(\textwidth-\wd0)/12\relax}%
      \begin{tabular}{@{}>{\kern4.5pt}llccccc<{\kern4.5pt}@{}}
        \toprule
        \textbf{(b) LongBench v2 Suite} & \multicolumn{2}{c}{\textbf{Attention State Memory}} & \multicolumn{4}{c}{\textbf{Congested Long-Context Accuracy (\%, $\uparrow$)}} \\
        \cmidrule(r){1-1} \cmidrule(lr){2-3} \cmidrule(l){4-7}
        \textbf{Model Configuration} & \textbf{Pool Cap} & \textbf{Peak (Mean/Max)} & \textbf{Short (180)} & \textbf{Med.\ (215)} & \textbf{Long (108)} & \textbf{Overall (503)} \\
        \midrule
        Qwen3.5-9B (Original, Full Memory) & Unbounded & $2{,}918 / 5{,}024\text{ MB}$ & 61.11 & 49.77 & 47.22 & 53.28 \\
        Qwen3.5-9B (StreamingLLM, 640MB) & 640 MB & $638 / 640\text{ MB}$ & 49.44 & 30.70 & 37.04 & 38.77 \\
        \midrule
        \rowcolor{oursrow}
        \textbf{Qwen3.5-9B-DeltaSoftmax (Unlimited)} & Unlimited & $3{,}003 / 5{,}183\text{ MB}$ & 61.67 & \textbf{53.95} & 48.15 & \textbf{55.47} \\
        \rowcolor{oursrow}
        \textbf{Qwen3.5-9B-DeltaSoftmax (2048MB)} & 2048 MB & $1{,}745 / 2{,}048\text{ MB}$ & \textbf{62.22} & 51.63 & \textbf{49.07} & 54.87 \\
        \rowcolor{oursrow}
        \textbf{Qwen3.5-9B-DeltaSoftmax (640MB)} & 640 MB & $638 / 640\text{ MB}$ & 61.67 & 36.28 & 43.52 & 46.92 \\
        \bottomrule
      \end{tabular}
    \end{small}
  \end{center}
\end{table*}

\paragraph{Efficiency and Equivalence.}
Page-level erasure ($B{=}16$) keeps training lightweight while transferring cleanly to streaming KV removal (\cref{tab:ablation_evict,thm:equivalence}).
Relative to $B{=}1$ at $125\text{M}$, it cuts training memory from $44.0$ to $17.3\text{ GiB}$ and lifts throughput from $51.8$ to $80.9\text{K tok/s}$ while trimming KV from $72.8\%$ to $46.7\%$.
At inference, \emph{Hard Evict} ($\varepsilon{=}0.01$) matches \emph{Soft Read} on $4\text{K}$ FineWeb and zero-shot tasks without tuning while lowering $16\text{K}$ PG19 PPL from $27.22$ to $23.74$ (\cref{tab:matched_345m}).

\paragraph{Long-Range Retrieval.}
RULER retrieval at $345\text{M}$ depends on context type and extrapolation past the $4\text{K}$ training length (\cref{tab:matched_345m,app:345m_breakdown}).
On $4\text{K}$ essay contexts (S-NIAH-2), Hard Evict Delta-Softmax ($41.6\%$) and Delta-Softmax-H ($62.0\%$) outperform Gated DeltaNet ($11.2\%$) and Gated DeltaNet-H ($38.8\%$).
Delta-Softmax-H also achieves the best $8\text{K}$ multi-key recall (MK-NIAH-1).
Past the $4\text{K}$ training window, pure Gated DeltaNet scores higher on $16\text{K}$ S-NIAH ($14.6\%$ vs.\ $5.0\%$) as its recurrent layers avoid RoPE extrapolation on repetitive filler.

% Placed on Page 7 so double-column Table 6 floats to the top of Page 8 above Section 4.4.
% AUTO-GENERATED BY scripts/build_paper_assets.py -- DO NOT HAND-EDIT
\begin{table*}[t]
  \caption{\textbf{Controlled ablations on Qwen3.5-9B-DeltaSoftmax ($2048\text{ MB}$ pool; setup in \cref{app:9b_setup}).} Each ablation degrades congested LongBench v2 accuracy while leaving low-congestion EvalScope close to Full RLSE. Wall-clock RoPE evaluates the Full RLSE checkpoint on congested LongBench v2 (and RULER in \cref{app:9b_congestion}), omitting EvalScope (--).}
  \label{tab:ckv9b_ablations}
  \begin{center}
    \begin{small}
      \setlength{\tabcolsep}{2.4pt}
      \resizebox{\textwidth}{!}{%
      \begin{tabular}{lccccccccc}
        \toprule
        & \multicolumn{6}{c}{\textbf{EvalScope Reasoning \& Instructions (\%)}} & \multicolumn{3}{c}{\textbf{LongBench v2 (\%)}} \\
        \cmidrule(lr){2-7} \cmidrule(l){8-10}
        \textbf{Variant (2048MB Pool)} & \textbf{GPQA-D} & \textbf{HMMT Feb} & \textbf{HMMT Nov} & \textbf{IFEval} & \textbf{IFBench} & \textbf{5-Task Avg.} & \textbf{Med.} & \textbf{Long} & \textbf{Overall} \\
        \midrule
        \rowcolor{oursrow}
        \textbf{Qwen3.5-9B-DeltaSoftmax (Full RLSE)} & 82.32 & \textbf{80.00} & 76.67 & 91.31 & \textbf{64.00} & 78.86 & \textbf{51.63} & \textbf{49.07} & \textbf{54.87} \\
        \midrule
        \rowcolor{ablatrow}
        w/o Teacher Attention ($\lambda_{\mathrm{attn}} = 0$) & \textbf{83.33} & \textbf{80.00} & \textbf{80.00} & 90.57 & 61.67 & 79.11 & 41.40 & 43.52 & 49.70 \\
        \rowcolor{ablatrow}
        w/o Survival-Time RoPE (Wall-Clock) & -- & -- & -- & -- & -- & -- & 47.44 & 46.30 & 52.29 \\
        \rowcolor{ablatrow}
        GRPO-only Baseline & 82.32 & \textbf{80.00} & \textbf{80.00} & \textbf{92.98} & 62.67 & \textbf{79.59} & 46.98 & 46.30 & 52.09 \\
        \bottomrule
      \end{tabular}%
      }
    \end{small}
  \end{center}
\end{table*}

\subsection{Frontier-Scale Validation on Frozen Qwen3.5-9B}
\label{sec:exp_ckv9b}

\textbf{Qwen3.5-9B-DeltaSoftmax} adds $33.96\text{M}$ ($0.38\%$) erasure parameters to the $8$ full-attention layers of the frozen model via Zero-LoRA and RLSE (\cref{app:9b_setup}).
Stage~1 distills on $2{,}000$ open-source prompts, and Stage~2 trains on the $613$ prompts with $\ge 4\text{K}$ tokens.

\paragraph{Memory and Throughput.}
Over $4\text{K}$--$256\text{K}$ tokens, Delta-Softmax limits memory growth near full-memory speed (\cref{fig:ckv9b_262k,app:9b_scaling}).
Uncapped erasure cuts the memory slope by $43.8\%$.
Fixed $2048$ and $640\text{ MB}$ pools hold memory flat, shrinking $256\text{K}$ state $3.9\times$ and $12.0\times$.
At $256\text{K}$, decode speed is $2.8\%$--$3.0\%$ slower than full memory.

\paragraph{Reasoning and Instructions.}
Selective erasure improves frozen-backbone performance on five official EvalScope tasks~\citep{rein2024gpqa,balunovic2025matharena,zhou2023ifeval,pyatkin2025ifbench}.
Mean accuracy rises from $77.60\%$ to $80.13\%$ uncapped and $78.86\%$ at $2048\text{ MB}$ (\cref{tab:ckv9b_main}a).
Gains are largest on HMMT Feb25 (reasoning) and IFBench (instructions), with other tasks near full memory.

\paragraph{Long-Context Congestion.}
Under fixed caps, selective erasure beats full memory at moderate budgets and sliding windows under tight ones (\cref{tab:ckv9b_main}b, \cref{app:9b_congestion}).
On LongBench v2~\citep{bai2025longbench2}, $\bar{\gamma}_p$-ranked eviction at $2048\text{ MB}$ reaches $54.87\%$ vs.\ $53.28\%$ for full memory.
At $640\text{ MB}$, it beats StreamingLLM~\citep{xiao2024efficient}, scoring $46.92\%$ vs.\ $38.77\%$.
On $128\text{K}$ RULER, the gap widens to $68.34\%$ vs.\ $28.25\%$ for StreamingLLM.

\subsection{Ablations and Gate Analysis}
\label{sec:exp_ablations}

\paragraph{Controlled Ablations.}
Under $2048\text{ MB}$ congestion, both RLSE supervision and Survival-Time RoPE are essential for LongBench v2, whereas low-congestion EvalScope scores vary little (\cref{tab:ckv9b_ablations}).
First, removing teacher-attention supervision ($\lambda_{\mathrm{attn}}{=}0$) drops LongBench v2 from $54.87\%$ to $49.70\%$, and the GRPO-only baseline reaches only $52.09\%$.
Second, disabling Survival-Time RoPE on the same checkpoint lowers LongBench v2 to $52.29\%$.

\paragraph{Margins and Gates.}
Adaptive floors keep margins positive ($\kappa_h \in [0.324, 0.474]$) across all eight attention layers (\cref{app:gate_specialization}), while learned write gates and the thinking-span boost hold $\gamma_{h,p}$ lower on cold prefixes than on open reasoning spans (Layers $4$--$28$).

\section{Related Work}
\label{sec:related}

\paragraph{Recurrences and Hybrids.}
Recurrent models and their hybrids still trade unbounded recall against constant memory.
Linear recurrences~\citep{sun2023retentive,yang2024gated,gu2024mamba,dao2024transformers}, Delta-rule states~\citep{yang2024parallelizing,yang2025gated,hatamizadeh2026gdn2,zhang2026kdaplus,li2026eda}, and neural memories~\citep{behrouz2025titans,ji2026edgerock} bound state size yet alias past fixed capacity~\citep{arora2024zoology,hu2026capacity}.
To recover recall, hierarchical states~\citep{guo2026loglinear} and interleaved or routed hybrids~\citep{ren2025samba,kimi2025linear,qwen2026qwen35,he2025lalte,ark2026} grow memory with length, while write-time scorers and mergers~\citep{li2026gatesight,fu2026nca} lack retroactive erasure.
By contrast, Delta-Softmax-H combines exact attention recall with $0.0\text{ B/tok}$ bounded state.

\paragraph{In-Softmax Gating.}
Prior in-softmax gates and sparse selectors do not combine zero-drift key erasure with physical page removal.
Time and channel decay~\citep{press2022train,lin2025forgetting,lin2025acp,li2026fix,shin2026forget} fade co-aged facts, while append-only variants~\citep{liu2026fpa,yang2025path,ye2025differential} and block routers~\citep{yuan2025nsa,lu2025moba,li2026sas} retain $O(T)$ KV caches.
Internal dropping methods either leak unthresholded drift~\citep{anagnostidis2023dynamic,leviathan2025selective} or gate at write time and miss overwrites~\citep{sukhbaatar2021not,zeng2024attentiongate,lancucki2025dms,gu2026gating}.
By contrast, Delta-Softmax unifies zero-drift spherical-cap erasure with $B{=}16$ page removal and Survival-Time RoPE.

\paragraph{KV-Cache Compression.}
External KV-cache compression manages memory outside attention rather than learning erasure inside it.
Serving systems page KV memory~\citep{kwon2023efficient} alongside heuristic block eviction~\citep{chitty2025pagedeviction}, score proxies~\citep{xiao2024efficient,zhang2023h2o,li2024snapkv,xiao2025duoattention,cai2025rkv,devoto2026expected}, or budget rules~\citep{gossamer2026}.
Text-rewrite methods regenerate summaries~\citep{yang2025pencil,yu2026memagent}.
Learned policies instead rescore banks~\citep{cakar2026ssa,yang2026indexmem}, merge or drop tokens~\citep{nawrot2024dynamic,bui2026make,baek2026restorekv}, or train external scorers~\citep{liao2026gkv,moschella2026learning,dong2026foresightkv}.
By contrast, Delta-Softmax embeds page erasure in attention and serves arbitrary caps from one frozen checkpoint.

\section{Conclusion}
\label{sec:conclusion}

Delta-Softmax makes full attention key-selectively erasable, decoupling memory from length while preserving super-rank recall.
Its thresholded cosine kernel gives exponential zero-decay capacity, while page removal and Survival-Time RoPE enable $0.0\text{ B/tok}$ $3{:}1$ hybrids and double the test-time scaling log-slope.
Zero-LoRA and RLSE adapt frozen models via eviction RL and teacher-attention supervision on write gates.
Across $8\times$ extrapolation and pretraining, Delta-Softmax preserves recall at reduced KV; on frozen Qwen3.5-9B ($+0.38\%$), it beats full memory in $2048\text{ MB}$ and cuts $256\text{K}$ state $12.0\times$ in a $640\text{ MB}$ attention pool.

% \clearpage
\section*{Impact Statement}

This paper aims to advance sequence modeling and attention architectures for long-horizon reasoning under fixed memory budgets.
Under tight memory caps, lossy eviction can discard needed context, so safety-critical deployments should size pools conservatively.
We foresee no unique societal risks beyond those of general language models.

\section*{AI Disclosure Statement}
We used generative AI assistants to support code implementation and debugging, figure and table scripting, and literature search.
We also used them to edit portions of the manuscript for clarity and conciseness.
The authors conceived the research problem, designed the methodology and experiments, and reviewed all AI-assisted outputs.
All implementation components were validated through automated unit tests and parity checks against official benchmark evaluators.
Every reported metric comes directly from logged experimental runs, and the authors independently verified all formulations and citations against primary sources.
The authors take full responsibility for the content, code, and references of this paper.

\bibliography{references}
\bibliographystyle{icml2027}

%%%%%%%%%%%%%%%%%%%%%%%%%%%%%%%%%%%%%%%%%%%%%%%%%%%%%%%%%%%%%%%%%%%%%%%%%%%%%%%
% APPENDIX
%%%%%%%%%%%%%%%%%%%%%%%%%%%%%%%%%%%%%%%%%%%%%%%%%%%%%%%%%%%%%%%%%%%%%%%%%%%%%%%
\newpage
\appendix
\crefalias{section}{appendix}
\crefalias{subsection}{appendix}
\onecolumn

\section{Parameterization, Pool Reclamation, Objectives, and Kernels}
\label{app:kernels}

This section details erasure parameterization (\cref{app:param_details}), adaptive margin dynamics (\cref{app:adaptive_margin}), and physical pool reclamation (\cref{app:kernel_pool}).
It then formalizes pretraining regularizers (\cref{app:train_objectives}), Zero-LoRA adaptation and RLSE (\cref{app:zero_lora_method}), and fused Triton scans (\cref{app:kernel_pagemass}).

\subsection{Erasure Parameterization}
\label{app:param_details}

\paragraph{Row-Orthogonal Projections.}
Differentiable Newton--Schulz polar projection keeps each head's erasure projections nearly row-orthogonal without manifold optimizers.
During each training forward pass, we rescale an unconstrained parameter $V \in \mathbb{R}^{d_e \times D}$ by the Gershgorin upper bound of $V V^\top$ and run five matrix-multiplication iterations:
\[
  X_0 = \frac{V}{\sqrt{\|V V^\top\|_{\infty}}}, \qquad
  X_{k+1} = \frac{3}{2} X_k - \frac{1}{2} (X_k X_k^\top) X_k \quad (k = 0, \dots, 4),
\]
yielding $W = X_5$ satisfying $W W^\top \approx I_{d_e}$ ($d_e \le D$) for both $W_E^q$ and $W_E^k$.
Gradients backpropagate directly through all five steps into $V$ during training, while inference caches $W = X_5$ for zero runtime overhead.

\paragraph{Rectified Write Gates.}
Rectifying the write gate allows persistent pages to achieve an exact zero write gate ($\gamma_p = 0$).
In \cref{eq:param}, we apply $\tilde{\sigma}(z) = \mathrm{clip}\bigl((\sigma(z) - \gamma_{\min}) / (1 - \gamma_{\min}),\, 0,\, 1\bigr)$ to clip gate values below $\gamma_{\min}$ to exact zero.
Setting $\gamma_{\min} > 0$ creates an exact zero-decay zone for low-gate persistent anchors, whereas $\gamma_{\min} = 0$ reduces $\tilde{\sigma}$ to the standard logistic sigmoid.

\paragraph{Erasure-Rate Scales.}
Each key--value head learns a positive log-scale parameter $s_h$ that sets its erasure-rate scale $g_h = \exp(s_h)$ in \cref{eq:param}.
In $9\text{B}$ Zero-LoRA adaptation, we clamp $g_h \le 50$ to prevent unbounded erasure-rate spikes while keeping per-head erasure strength adaptive.

\paragraph{Biases and Salience.}
In $9\text{B}$ Zero-LoRA modules, page-key construction adds clamped projection biases and learned token salience so anchor tokens dominate each $B$-token summary (native $125\text{M}$--$345\text{M}$ pretraining uses unweighted page sums without bias clamping).
Each token projects $z_t^q = W_E^q x_t + b_q$ and $z_j^k = W_E^k x_j + b_k$ with bias norms clamped to $\|b_q\|_2, \|b_k\|_2 \le 0.35$.
Normalized token directions $w_j = \mathrm{Norm}(z_j^k)$ are then weighted by $s_j = \softplus(w_s^\top x_j + b_s)$ and normalized into $\hat{w}_p = \mathrm{Norm}\bigl(\tfrac{1}{B}\sum_{j \in I_p} s_j w_j\bigr)$.

\paragraph{Reasoning Delimiters.}
For reasoning models with explicit thinking delimiters (\texttt{<think>} and \texttt{</think>}), Qwen3.5-9B-DeltaSoftmax binds coordinate $1$ ($\mathbf{e}_1$) of $\mathbb{S}^{d_e - 1}$ and a write-gate boost to thinking-span state.
Tokens outside open thinking spans set $w_{j,1} = 0$, whereas tokens inside open spans set $w_{j,1} = \sigma(0.62 + b_{\mathrm{span}})$ while rescaling remaining coordinates by $\sqrt{1 - w_{j,1}^2}$ and adding $1 + \softplus(b_{\mathrm{span}})$ to write-gate logits.
Non-delimiter queries enforce $\hat{u}_{\tau,1} = 0$ while $\mathcal{R}_{\mathrm{cold}}$ whitens coordinates $2{:}d_e$.
Turn-end \texttt{<|im\_end|>} delimiters instead set $\hat{u}_\tau = \mathbf{e}_1$ with $\beta_\tau = 16 + g\,\softplus(b_{\mathrm{end}})$, clearing completed reasoning drafts without disturbing non-thinking pages.

\subsection{Adaptive Margin Parameterization and Dynamics}
\label{app:adaptive_margin}

\paragraph{Smooth Margin Parameterization.}
Each head parameterizes its effective margin smoothly above a non-gradient floor $\kappa_h^{\mathrm{adapt}}$ to prevent background leakage without dead-zone gradients:
\begin{equation}
  \label{eq:adaptive_margin}
  \kappa_h = \kappa_h^{\mathrm{adapt}} + (1 - \kappa_h^{\mathrm{adapt}})\,\sigma(m_h),
\end{equation}
where $m_h$ is a per-head trainable scalar clamped to $[-6, 6]$.
This mapping guarantees $\kappa_h \in (\kappa_h^{\mathrm{adapt}}, 1)$ with non-vanishing gradients and lets each head tighten its threshold smoothly above the floor.

\paragraph{Training-Time Floor Updates.}
During native pretraining and Stage-1 Zero-LoRA distillation, each head updates its floor $\kappa_h^{\mathrm{adapt}}$ via an exponential moving average of the $q$-th quantile of distant background cosine similarities.
Each step evaluates page-token pairs separated by at least $\Delta_{\mathrm{nl}} > 0$ ($\tau - pB \ge \Delta_{\mathrm{nl}}$; subsampled intra-document in Stage~1) to obtain the $q$-th cosine-similarity quantile $q_h^{\mathrm{batch}}$ ($q = 0.99$).
Clamping $q_h^{\mathrm{batch}}$ to $[\kappa_{\min}, \kappa_{\max}]$ and averaging across data-parallel ranks updates $\kappa_h^{\mathrm{adapt}} \leftarrow (1 - \eta)\,\kappa_h^{\mathrm{adapt}} + \eta\,q_h^{\mathrm{batch}}$ online in pretraining and post-backward in Stage~1.

\paragraph{Stage-2 and Inference.}
Once background geometry is calibrated, floor tracking stops so downstream optimization and deployment preserve zero-leakage guarantees with zero runtime cost.
In Stage-2 Zero-LoRA adaptation, both $(W_E^q, W_E^k)$ and the calibrated floor $\kappa_h^{\mathrm{adapt}}$ remain fixed while $m_h$ adjusts gently above the floor.
At inference, both $\kappa_h^{\mathrm{adapt}}$ and $m_h$ freeze completely into a static per-head constant $\kappa_h$ with zero test-time quantile computation.

\subsection{Hard-Eviction Physical Pool Reclaim}
\label{app:kernel_pool}

A shared static block pool enforces strict $O(1)$ serving memory via zero-copy slot recycling and semantic-first watermark eviction (\cref{alg:pool}).
All $L_{\mathrm{full}}$ full-attention layers draw from one pre-allocated physical block pool of $C_{\mathrm{phys}}$ slots managed by an $O(1)$ free-slot stack with per-layer quota $C_{\mathrm{layer}} = \lfloor C_{\mathrm{phys}} / L_{\mathrm{full}} \rfloor$.
Threshold-erased pages return slots immediately, and watermark pressure reclaims unprotected pages from over-quota layers with zero buffer growth.

\begin{algorithm}[!htb]
  \caption{Bounded-State Streaming Step with Threshold Removal and Semantic-First Watermark Eviction}
  \label{alg:pool}
  \begin{algorithmic}[1]
    \STATE {\bfseries State:} Pre-allocated pool $(K, V, \hat{W}, \Gamma, \tilde{\ell})$ of $C_{\mathrm{phys}}$ slots, free stack $\mathcal{F}$, per-layer quota $C_{\mathrm{layer}}$, threshold $\varepsilon = 0.01$
    \STATE Update active non-sink completed pages of calling layer $l$ via thresholded cosine kernel \cref{eq:cosine_kernel} and return dead slots where $\max_h \tilde{\ell}_{h,p} < \ln \varepsilon$ onto $\mathcal{F}$ on page boundaries
    \STATE Compute intrinsic Survival-Time RoPE positions $t_{\mathrm{surv}}(n, j) = n B + j$ across surviving pages $n = 0, \dots, P_{\mathrm{act}} - 1$
    \IF{new completed pages $n_{\mathrm{new}} > |\mathcal{F}|$}
    \STATE Collect non-sink, non-recent candidate slots $\mathcal{C}$ from layers exceeding $C_{\mathrm{layer}}$ (falling back globally across all layers if $|\mathcal{C}| < n_{\mathrm{new}} - |\mathcal{F}|$, then relaxing recent/sink protection only if needed)
    \STATE Compute head-max log-survival bias $s_p \gets \max_h \tilde{\ell}_{h,p}$ and mean write gate $\bar{\gamma}_p \gets \frac{1}{H_k}\sum_{h=1}^{H_k} \gamma_{h,p}$ for all $p \in \mathcal{C}$
    \STATE Select $k = n_{\mathrm{new}} - |\mathcal{F}|$ victims minimizing $(\mathbb{I}[s_p \ge -10^{-4}],\; s_p,\; -\bar{\gamma}_p)$ (ties broken by layer excess and page age) and push their slots onto $\mathcal{F}$
    \ENDIF
    \STATE Pop $n_{\mathrm{new}}$ slots from $\mathcal{F}$ and write $(K, V, \hat{W}, \Gamma, \tilde{\ell}=\mathbf{0})$ in place
  \end{algorithmic}
\end{algorithm}

\subsection{Pretraining Objectives and Regularizers}
\label{app:train_objectives}

\paragraph{Spherical Isotropy Regularizer.}
The covariance-whitening regularizer $\mathcal{R}_{\mathrm{cold}}$ spreads normalized erasure vectors uniformly across the unit sphere $\mathbb{S}^{d_e - 1}$ by matching their first two empirical moments, adapting hyperspherical uniformity and covariance-whitening penalties~\citep{wang2020understanding,bardes2022vicreg}.
For a uniform random vector $z \in \mathbb{S}^{d_e - 1}$, symmetry forces $\mathbb{E}[z] = \mathbf{0}$ and $\mathbb{E}[z z^\top] = \frac{1}{d_e} I_{d_e}$.
Given a batch of unit vectors $Z = \{z_n\}_{n=1}^N \subset \mathbb{S}^{d_e - 1}$ with mean $\mu = \frac{1}{N}\sum_{n=1}^N z_n$ and second moment $\Sigma = \frac{1}{N}\sum_{n=1}^N z_n z_n^\top$, we define
\[
  \mathcal{R}_{\mathrm{iso}}(Z) = \|\mu\|_2^2 + \left\|\Sigma - \frac{1}{d_e} I_{d_e}\right\|_F^2.
\]
The regularizer $\mathcal{R}_{\mathrm{cold}}$ in \cref{eq:pretrain_loss,eq:zero_lora_distill} averages the sum of $\mathcal{R}_{\mathrm{iso}}$ across normalized queries $\hat{u}_t$, token keys $\mathrm{Norm}(W_E^k x_t)$, and page keys $\hat{w}_p$ over all $L_{\mathrm{full}}$ full-attention layers and $H_k$ key--value heads.
Applying $\mathcal{R}_{\mathrm{cold}}$ as a training-only loss with stop-gradient on $x_t$ aligns $(W_E^q, W_E^k)$ without distorting backbone representations or introducing non-causal batch statistics at inference.

\paragraph{Differentiable Sparsity Budget.}
During native pretraining, $\mathcal{L}_{\mathrm{budget}}$ in \cref{eq:pretrain_loss} relaxes the hard page-survival indicator $\mathbb{I}[\max_h \tilde{\ell}_{h,p}(T) \ge \ln \varepsilon]$ (\cref{thm:equivalence}) into a smooth per-layer survival hinge $\mathcal{L}_{\mathrm{budget}}^{\mathrm{pre}}$.
Consider a length-$T$ training sequence with $P = \lfloor T / B \rfloor$ completed pages across all $L_{\mathrm{full}}$ full-attention layers ($L_{\mathrm{full}} = L$ in pure Delta-Softmax and $L / 4$ in a $3{:}1$ hybrid).
Because a page stays physically allocated whenever any key--value head $h \in \{1, \dots, H_k\}$ retains it, layer $l \in \{1, \dots, L_{\mathrm{full}}\}$ summarizes each completed page $p \in \{1, \dots, P\}$ by its terminal head-max log-survival bias $s_{l,p} = \max_{h} \tilde{\ell}_{l,h,p}(T)$.
We then map $s_{l,p}$ through the logistic sigmoid $\sigma(\cdot)$ to form a differentiable survival fraction $\bar{r}_l \in (0, 1)$ and penalize excess retention above ceiling $r_{\mathrm{target}} \in [0, 1)$:
\begin{equation}
  \label{eq:budget_loss}
  \bar{r}_l = \frac{1}{P} \sum_{p=1}^{P} \sigma\!\left(\frac{s_{l,p} - (\ln \varepsilon_{\mathrm{train}} - \delta_b)}{\tau_b}\right),
  \qquad
  \mathcal{L}_{\mathrm{budget}}^{\mathrm{pre}} = \frac{1}{L_{\mathrm{full}}} \sum_{l=1}^{L_{\mathrm{full}}} \ReLU(\bar{r}_l - r_{\mathrm{target}}),
\end{equation}
averaged over sequences in each batch.
Here $\varepsilon_{\mathrm{train}} \in (0, 1)$ is the training threshold and $\tau_b > 0$ is the sigmoid temperature.
Subtracting safety margin $\delta_b > 0$ drives pruned pages strictly below $\ln \varepsilon_{\mathrm{train}}$ so they clear hard eviction cleanly, while the hinge vanishes once $\bar{r}_l \le r_{\mathrm{target}}$ (hyperparameters in \cref{app:configs}).

\subsection{Zero-LoRA Adaptation and RLSE Formulation}
\label{app:zero_lora_method}

\paragraph{Zero-Start Initialization.}
Zero-LoRA initializes the attached erasure modules $\theta_E^{(l)}$ (\cref{eq:param,eq:adaptive_margin}) so the adapted policy $\pi_{\theta_E}$ starts aligned with the frozen model $\pi_{\mathrm{full}}$.
Setting the initial erasure-rate bias $b_\beta$ negatively keeps $\tilde{\ell}_{h,p}(t) \approx 0$ at step zero across all $L_{\mathrm{full}}$ full-attention layers and $H_k$ key--value heads.
This zero-erasure initialization prevents an abrupt distribution shift at the start of Stage~1 while allowing optimization to activate selective erasure smoothly.

\paragraph{Stage-1 Budgeted Distillation.}
Stage~1 pairs a quadratic active-token penalty $\mathcal{L}_{\mathrm{budget}}^{\mathrm{OPD}}$ with a write-gate openness hinge so distillation drives non-trivial erasure against a zero-erasure teacher.
Because the full-memory teacher $\pi_{\mathrm{full}}$ never erases (and raw language-modeling loss on a frozen backbone favors constant no-op softmax gates~\citep{gu2026gating}), \cref{eq:zero_lora_distill} pairs on-policy reverse-KL self-distillation~\citep{agarwal2024onpolicy} and $\mathcal{R}_{\mathrm{cold}}$ with active-state contraction.
Across chunked forward passes, let $\bar{N}_{\mathrm{act}} = \frac{B}{L_{\mathrm{full}}}\sum_{l=1}^{L_{\mathrm{full}}}\sum_{p} \max_h \exp(\tilde{\ell}_{l,h,p})$ denote mean expected surviving tokens across active completed pages relative to target active budget $N_{\mathrm{target}}$.
Stage~1 instantiates $\mathcal{L}_{\mathrm{budget}}$ in \cref{eq:zero_lora_distill} as
\[
  \mathcal{L}_{\mathrm{budget}}^{\mathrm{OPD}} = \left(\frac{\ReLU(\bar{N}_{\mathrm{act}} - N_{\mathrm{target}})}{N_{\mathrm{target}}}\right)^{\!2},
\]
augmented by a write-gate openness hinge $\lambda_{\mathrm{open}}\,\ReLU(\gamma_{\mathrm{open}} - \bar{\gamma})^2$ that prevents trivial gate closure ($\gamma_p \to 0$).
Training schedules and rollout chunking appear in \cref{app:9b_setup}.

\paragraph{Stochastic Eviction Policy.}
Under congested per-layer page caps $C_{\mathrm{cap}}$, Stage~2 samples watermark victims stochastically from head-aggregated erasure decay and write vulnerability.
During chunked streaming rollouts, threshold removal first frees pages below $\ln \varepsilon$ (\cref{alg:pool}).
Whenever surviving pages still exceed $C_{\mathrm{cap}}$ by $k > 0$ slots, the eviction policy scores candidate pages $p \in \mathcal{C}$ (excluding protected sink and recent pages) by combining head-aggregated decay $d_p \in [0, 1)$ and mean write gate $\bar{\gamma}_p \in [0, 1)$:
\[
  d_p = 1 - \exp\!\Bigl(\tfrac{1}{2}\max_h \tilde{\ell}_{h,p} + \tfrac{1}{2 H_k}\sum_{h=1}^{H_k} \tilde{\ell}_{h,p}\Bigr),
  \qquad
  \pi_{\mathrm{ev}}(p \mid \mathcal{C}) = \frac{\exp\bigl((d_p + \bar{\gamma}_p) / \tau_{\mathrm{ev}}\bigr)}{\sum_{q \in \mathcal{C}} \exp\bigl((d_q + \bar{\gamma}_q) / \tau_{\mathrm{ev}}\bigr)}.
\]
The smooth sum $d_p + \bar{\gamma}_p$ provides a differentiable training surrogate for the two-tier inference ranking (\cref{alg:pool}) while reducing to $\bar{\gamma}_p$ on untouched pages.
To focus rollout exploration on vulnerable pages while retaining dense full-set gradients during replay, Stage~2 draws $k$ pages without replacement at temperature $\tau_{\mathrm{ev}} > 0$ from the top-$k_{\mathrm{pool}}$ candidates ($k_{\mathrm{pool}} = \min(|\mathcal{C}|, \max(16, 2k))$).

\paragraph{Dual-Clip PPO Objective.}
Stage~2 updates gate parameters across $G$ stochastic eviction rollouts per sequence by combining the low-entropy spike-penalized reward of ForesightKV~\citep{dong2026foresightkv} with Dual-Clip PPO~\citep{ye2020mastering}.
Over the lowest-entropy token fraction $q_{\mathrm{ent}} \in (0, 1]$ (denoted $\mathcal{T}_{\mathrm{low}}$, weighted by $w_t = \alpha_{\mathrm{ans}} \ge 1$ on answer tokens and $1$ elsewhere), we compare rollout token NLL $L_t^{(g)}$ against frozen teacher NLL $L_t^{\mathrm{full}}$ via $\delta_t^{(g)} = L_t^{\mathrm{full}} - L_t^{(g)}$:
\[
  R^{(g)} = -\frac{1}{\sum_{t \in \mathcal{T}_{\mathrm{low}}} w_t} \sum_{t \in \mathcal{T}_{\mathrm{low}}} w_t \Bigl(\ReLU\bigl(-\delta_t^{(g)}\bigr) + \bigl(\delta_t^{(g)}\bigr)^2 \mathbb{I}\bigl[\delta_t^{(g)} < \tau_{\mathrm{spike}}\bigr]\Bigr).
\]
Rewards are standardized within each group into advantages $\hat{A}^{(g)}$.
Across PPO epochs, replaying each sampled action set evaluates per-action ratios $\rho_e^{(g)} = \pi_{\mathrm{ev}}(a_e^{(g)} \mid \mathcal{C}) / \pi_{\mathrm{old}}(a_e^{(g)} \mid \mathcal{C})$ under the full candidate softmax (log-ratios clamped to $[-4, 4]$) alongside sampled reverse-KL regularization against the post-reset Stage-1 reference.
The Dual-Clip PPO surrogate ($c_{\mathrm{dual}} > 1$) in \cref{eq:stage2_ppo} bounds negative-advantage updates:
\[
  J_{\mathrm{dual}}(\rho, \hat{A}) =
  \begin{cases}
    \min\bigl(\rho\,\hat{A},\, (1 + \epsilon)\hat{A}\bigr), & \hat{A} \ge 0, \\
    \max\bigl(\min(\rho\,\hat{A},\, (1 - \epsilon)\hat{A}),\, c_{\mathrm{dual}}\hat{A}\bigr), & \hat{A} < 0.
  \end{cases}
\]

\paragraph{Teacher-Attention Loss.}
Whereas external RL eviction policies pretrain separate token scorers via future-attention ranking~\citep{dong2026foresightkv}, RLSE co-optimizes $\mathcal{L}_{\mathrm{attn}}$ directly on the in-softmax write gates $\gamma_{l,h,p}$ from a single full-memory teacher pass over each completed trajectory.
Aggregating query-weighted teacher attention received by each completed page $p$ in layer $l$ and head $h$ (upweighting prompt-tail and final-answer queries) yields page utility $u_{l,h,p} \ge 0$, whose per-head ranking defines the top-$\alpha_+$ anchor set $\mathcal{P}_{l,h}^+$ and bottom-$\alpha_-$ filler set $\mathcal{P}_{l,h}^-$ ($\alpha_+ + \alpha_- \le 1$).
Let $d_{l,h,p} = 1 - \exp(\tilde{\ell}_{l,h,p}(T)) \in [0, 1)$ denote terminal decay and apply straight-through gradients across the $\gamma_{\min}$ floor so clipped anchors retain polarization signal.
Averaging over all $L_{\mathrm{full}}$ layers and $H_k$ heads gives $\mathcal{L}_{\mathrm{attn}} = \frac{1}{L_{\mathrm{full}} H_k}\sum_{l,h} \mathcal{L}_{\mathrm{attn}}^{(l,h)}$, where
\begin{equation}
  \label{eq:teacher_attn_loss}
  \mathcal{L}_{\mathrm{attn}}^{(l,h)} = \frac{1}{|\mathcal{P}_{l,h}^+|}\sum_{p \in \mathcal{P}_{l,h}^+}\!\bigl(\gamma_{l,h,p}^2 + \tfrac{1}{2} d_{l,h,p}\bigr) + \frac{1}{|\mathcal{P}_{l,h}^-|}\sum_{q \in \mathcal{P}_{l,h}^-} \ReLU(\gamma_{\mathrm{fill}} - \gamma_{l,h,q})^2 + \mathcal{L}_{\mathrm{pair}}(\mathcal{P}_{l,h}^+, \mathcal{P}_{l,h}^-).
\end{equation}
Here $\gamma_{\mathrm{fill}} \in (0, 1)$ is the target filler floor, and $\mathcal{L}_{\mathrm{pair}}$ applies a smooth softplus margin separating filler eviction scores $\operatorname{sg}(d_{l,h,q}) + \gamma_{l,h,q}$ above anchor scores $d_{l,h,p} + \gamma_{l,h,p}$ with stop-gradient $\operatorname{sg}(\cdot)$ preventing global erasure-rate inflation on non-overwritten filler (hyperparameters in \cref{app:9b_setup}).

\subsection{Fused Page Log-Survival Prefix and Backward Scans}
\label{app:kernel_pagemass}

Page-level aggregation and fused Triton kernels compute survival biases and attention without storing dense $O(B_{\mathrm{sz}} H_k T^2)$ token masks for batch size $B_{\mathrm{sz}}$.
Averaging erasure keys and write gates across length-$B$ pages cuts pairwise inner-product FLOPs and bias storage by $B\times$ (\cref{tab:ablation_evict}).
In the survival scan (\cref{alg:page_mass}), the forward scan kernel streams time tiles in FP32 SRAM for each batch-head-page triple.
The matching backward scan kernel sweeps tiles in reverse without storing intermediate hinge states.
A page-biased FlashAttention-2~\citep{dao2023flashattention2} kernel then injects $\tilde{\ell}_{h,\lceil i / B \rceil}(t)$ on the fly during tiled softmax rescaling with lock-free in-register GQA backward reductions.

\begin{algorithm}[!htb]
  \caption{Fused Page Log-Survival Forward Prefix Scan and Backward Gradient Scan (per batch $b$, head $h$, page $p$)}
  \label{alg:page_mass}
  \begin{algorithmic}[1]
    \STATE {\bfseries Input:} Similarity row $S_{p, 1:T}$ ($S_{p,\tau} = \hat{w}_p^\top \hat{u}_\tau$), erasure rates $\beta_{1:T}$, write gate $\gamma_p$, margin $\kappa_h$, page size $B$, tile $B_T$
    \STATE $t_{\mathrm{start}} \gets \lfloor pB / B_T \rfloor B_T + 1$, \quad $\delta^{-1} \gets 1 / \max(1 - \kappa_h, 10^{-4})$, \quad $c \gets 0$
    \FOR{$t_0 = t_{\mathrm{start}}$ {\bfseries to} $T$ {\bfseries step} $B_T$}
    \STATE Load tile $\tau \in [t_0, \min(t_0 + B_T - 1, T)]$ with active mask $a_\tau = \mathbb{I}[\tau > pB]$
    \STATE $r_\tau \gets a_\tau \cdot \max(S_{p,\tau} - \kappa_h, 0) \cdot \delta^{-1}$, \quad $\Delta E_\tau \gets \gamma_p \beta_\tau r_\tau^2$
    \STATE $\tilde{\ell}_p(\tau) \gets -(c + \operatorname{cumsum}(\Delta E)_\tau)$, \quad $c \gets c + \sum_\tau \Delta E_\tau$
    \ENDFOR
    \STATE Store $\tilde{\ell}_p(1:T)$ and terminal log-survival bias $\tilde{\ell}_p^{\mathrm{end}} \gets -c$
    \STATE $s \gets \partial \mathcal{L} / \partial \tilde{\ell}_p^{\mathrm{end}}$, \quad $d\gamma_p \gets 0$, \quad $d\kappa_{\mathrm{loc}} \gets 0$
    \FOR{$t_0$ {\bfseries in reverse tiles down to} $t_{\mathrm{start}}$}
    \STATE $g_\tau \gets -(s + \operatorname{rev\_cumsum}(\partial \mathcal{L} / \partial \tilde{\ell}_p)_\tau)$ on $\tau > pB$; update $s$
    \STATE Recompute $r_\tau = \max(S_{p,\tau} - \kappa_h, 0)\delta^{-1}$ on $\mathcal{P} = \{\tau > pB : S_{p,\tau} > \kappa_h\}$
    \STATE $d\gamma_p \gets d\gamma_p + \sum_{\tau \in \mathcal{P}} g_\tau \beta_\tau r_\tau^2$; atomic-add $g_\tau \gamma_p r_\tau^2$ into $d\beta_\tau$ for $\tau \in \mathcal{P}$
    \STATE $dS_{p,\tau} \gets 2 g_\tau \gamma_p \beta_\tau r_\tau \delta^{-1} \mathbb{I}[\tau \in \mathcal{P}]$; $d\kappa_{\mathrm{loc}} \gets d\kappa_{\mathrm{loc}} + \sum_{\tau \in \mathcal{P}} dS_{p,\tau}(r_\tau - 1)$ (for $1 - \kappa_h > 10^{-4}$)
    \ENDFOR
    \STATE Store $d\gamma_p$ and atomic-add $d\kappa_{\mathrm{loc}}$ into per-head $d\kappa_h$
  \end{algorithmic}
\end{algorithm}

\FloatBarrier
\section{Proofs of Theoretical Results}
\label{app:proofs}

This appendix provides complete proofs for \cref{thm:capacity,prop:separability,thm:equivalence,prop:scaling}.

\subsection{Proof of \texorpdfstring{\cref{thm:capacity}}{Theorem 3.1}: Interference-Free Erasure Capacity}
\label{app:proof_capacity}

\begin{proof}
We establish the two linear upper bounds and the exponential cosine-margin lower bound for all $d_e \ge 1$.

\paragraph{Nonnegative Rank Bound.}
We first show that any nonnegative bilinear erasure kernel on $\mathbb{R}_{\ge 0}^r$ supports at most $r$ interference-free channels.
Suppose $\tilde{q}_1, \dots, \tilde{q}_N \in \mathbb{R}_{\ge 0}^r$ and $\tilde{k}_1, \dots, \tilde{k}_N \in \mathbb{R}_{\ge 0}^r$ satisfy $\tilde{q}_a^\top \tilde{k}_a > 0$ for every $a$ and $\tilde{q}_a^\top \tilde{k}_b = 0$ for all $a \neq b$ (nonnegativity ensures monotone decay $\Delta E \ge 0$).
Because every entry is nonnegative, $\tilde{q}_a^\top \tilde{k}_b = 0 \iff \supp(\tilde{q}_a) \cap \supp(\tilde{k}_b) = \emptyset$.
Each channel $a$ owns at least one active coordinate $c(a) \in \supp(\tilde{q}_a) \cap \supp(\tilde{k}_a) \subseteq \{1, \dots, r\}$.
For $b \neq a$, $c(a) \in \supp(\tilde{q}_a)$ implies $c(a) \notin \supp(\tilde{k}_b)$, so $c(a) \neq c(b)$.
Thus $a \mapsto c(a)$ injects $\{1, \dots, N\}$ into $\{1, \dots, r\}$, proving $N \le r$ (equivalently, the diagonal Gram matrix $Q^\top K$ has rank $N \le r$).

\paragraph{Symmetric Zero-Margin Bound.}
We next prove by induction on $d_e \ge 1$ that symmetric zero-margin $\ReLU(\hat{w}_a^\top \hat{w}_b)$ on $\mathbb{S}^{d_e - 1}$ supports at most $2 d_e$ mutually non-interfering keys ($\hat{w}_a^\top \hat{w}_b \le 0$ for all $a \neq b$).
For $d_e = 1$, $\mathbb{S}^0 = \{-1, +1\}$ yields $N \le 2$.
For $d_e \ge 2$, rotate coordinates so $\hat{w}_1 = \mathbf{e}_{d_e}$; then $w_{b, d_e} = \hat{w}_b^\top \mathbf{e}_{d_e} \le 0$ for all $b \ge 2$.
If some $\hat{w}_b = -\mathbf{e}_{d_e}$, every remaining $c \notin \{1, b\}$ satisfies $w_{c, d_e} \le 0$ and $-w_{c, d_e} \le 0$.
Hence $w_{c, d_e} = 0$, so the $N - 2$ remaining vectors lie in $\mathbb{S}^{d_e - 2}$ with nonpositive pairwise inner products; by induction $N - 2 \le 2(d_e - 1)$ and $N \le 2 d_e$.
Otherwise $w_{b, d_e} \in (-1, 0]$ for all $b \ge 2$, so each orthogonal projection $v_b = \hat{w}_b - w_{b, d_e}\mathbf{e}_{d_e} \in \mathbf{e}_{d_e}^\perp$ is nonzero.
For distinct $a, b \ge 2$, $v_a^\top v_b = \hat{w}_a^\top \hat{w}_b - w_{a, d_e} w_{b, d_e} \le 0$ because $\hat{w}_a^\top \hat{w}_b \le 0$ and $w_{a, d_e} w_{b, d_e} \ge 0$.
Normalizing $\{v_b\}_{b=2}^N$ yields $N - 1$ distinct vectors in $\mathbb{S}^{d_e - 2}$ with nonpositive pairwise inner products, so by induction $N - 1 \le 2(d_e - 1)$ and $N \le 2 d_e - 1 < 2 d_e$.

\paragraph{Cosine-Margin Lower Bound.}
We finally show that a maximal $\kappa$-separated code on $\mathbb{S}^{d_e - 1}$ yields at least $\exp(\frac{1}{4} d_e \kappa^2)$ interference-free keys for any $\kappa \in (0, 1)$.
For $d_e = 1$, $\mathbb{S}^0 = \{-1, +1\}$ already yields $N = 2 > e^{1/4} > \exp(\frac{1}{4} \kappa^2)$ keys with $\hat{w}_1^\top \hat{w}_2 = -1 \le \kappa$.
For $d_e \ge 2$, let $\mu_{\mathbb{S}}$ denote normalized surface measure on $\mathbb{S}^{d_e - 1}$ and let $\{\hat{w}_1, \dots, \hat{w}_N\} \subset \mathbb{S}^{d_e - 1}$ be a maximal code satisfying $\hat{w}_a^\top \hat{w}_b \le \kappa$ for all $a \neq b$.
Maximality implies $\mathbb{S}^{d_e - 1} = \bigcup_{a=1}^N C(\hat{w}_a, \kappa)$ where $C(\hat{w}, \kappa) = \{\hat{z} : \hat{z}^\top \hat{w} > \kappa\}$, so the union bound and rotational invariance give $1 \le N\,\mu_{\mathbb{S}}(C(\mathbf{e}_1, \kappa))$.
For $d_e = 2$, Jordan's inequality yields $\mu_{\mathbb{S}}(C(\mathbf{e}_1, \kappa)) = (\arccos \kappa)/\pi \le \frac{1}{2}\sqrt{1 - \kappa^2} \le \frac{1}{2}\exp(-\frac{1}{2}\kappa^2) < \exp(-\frac{1}{4} d_e \kappa^2)$.
For $d_e \ge 3$, substituting $t = \sqrt{\kappa^2 + (1 - \kappa^2)s^2}$ on $s \in [0, 1]$ gives $1 - t^2 = (1 - \kappa^2)(1 - s^2)$ and $dt = (1 - \kappa^2)(s / t)\,ds$ with $s / t \le 1$; combining this with denominator symmetry ($\int_{-1}^1 = 2\int_0^1$) and $d_e - 1 \ge d_e / 2$ yields
\[
  \mu_{\mathbb{S}}\bigl(C(\mathbf{e}_1, \kappa)\bigr) = \frac{\int_\kappa^1 (1 - t^2)^{\frac{d_e - 3}{2}} dt}{\int_{-1}^1 (1 - s^2)^{\frac{d_e - 3}{2}} ds} \le \frac{1}{2}(1 - \kappa^2)^{\frac{d_e - 1}{2}} \le \exp\!\left(-\frac{1}{4} d_e \kappa^2\right).
\]
Hence $N \ge \exp(\frac{1}{4} d_e \kappa^2)$ for all $d_e \ge 1$.
On this code, targeting key $a$ with $\hat{u}_{\tau} = \hat{w}_a$ and $\beta_{\tau}, \gamma_{a} > 0$ produces $\Delta E_{\tau,a} = \beta_{\tau} \gamma_{a} > 0$, while $\ReLU(\hat{w}_a^\top \hat{w}_b - \kappa) = 0$ enforces $\Delta E_{\tau,b} = 0$ for every $b \neq a$ over any horizon.
\end{proof}

\subsection{Proof of \texorpdfstring{\cref{prop:separability}}{Proposition 3.2}: Inclusion of FoX and Co-Aged Separability}
\label{app:proof_separability}

\begin{proof}
We establish the exact FoX reduction, scalar-gate monotonicity on co-aged entries, and unbounded separation under \cref{eq:cosine_kernel}.

\paragraph{Inclusion of FoX.}
Delta-Softmax recovers Forgetting Attention~\citep{lin2025forgetting} exactly at $B = 1$ with matched head-group gate sharing.
Setting $\hat{u}_{\tau} = \hat{w}_{i} = \mathbf{e}_1$ gives $\ReLU(\hat{u}_{\tau}^\top \hat{w}_{i} - \kappa)/(1 - \kappa) = \ReLU(1 - \kappa)/(1 - \kappa) = 1$ for any $\kappa \in (0, 1)$.
Choosing $\beta_{\tau} = -\log f_\tau \ge 0$ (which for FoX's $f_\tau = \sigma(z_\tau)$ satisfies $-\log \sigma(z_\tau) = \softplus(-z_\tau)$ as in \cref{eq:param}) yields $\Delta E_{\tau,i} = -\gamma_i \log f_\tau$ in \cref{eq:cosine_kernel}.
Taking the boundary limit $\gamma_i \to 1^-$ gives $\tilde{\ell}_{i}(t) = \sum_{\tau=i+1}^t \log f_\tau$, identically reproducing FoX.

\paragraph{Scalar-Gate Monotonicity.}
Under scalar forget gates $f_\tau \in (0, 1]$, later events cannot reverse or widen the survival gap between two entries written at $t_1 \le t_2$.
For every horizon $T \ge t_2$, all decay terms after $t_2$ cancel identically:
\[
  \tilde{\ell}_{t_2}(T) - \tilde{\ell}_{t_1}(T)
  = \sum_{\tau = t_2 + 1}^{T} \log f_\tau - \sum_{\tau = t_1 + 1}^{T} \log f_\tau
  = -\sum_{\tau = t_1 + 1}^{t_2} \log f_\tau \ge 0.
\]
Hence the earlier entry can never retain strictly higher survival weight than the later entry under any subsequent stream.

\paragraph{Co-Aged Separability.}
By contrast, \cref{eq:cosine_kernel} separates co-aged keys arbitrarily far for any $\kappa \in (0, 1)$ and $d_e \ge 1$.
Select unit page keys with $\hat{w}_{\mathrm{hot}}^\top \hat{w}_{\mathrm{cold}} \le \kappa$ (for instance $\hat{w}_{\mathrm{hot}} = -\hat{w}_{\mathrm{cold}}$) and $\gamma_{\mathrm{hot}} > 0$.
Consider a query stream whose $K$ overwrite steps $\tau_1 < \dots < \tau_K$ occur after hot-page completion ($\tau_m > p_{\mathrm{hot}} B$, $T \ge \tau_K$) with $\hat{u}_{\tau_m} = \hat{w}_{\mathrm{hot}}$ and $\beta_{\tau_m} \ge \beta_{\min} > 0$, while all non-overwrite steps after $p_{\mathrm{cold}} B$ satisfy $\hat{u}_\tau^\top \hat{w}_{\mathrm{cold}} \le \kappa$.
Because $\hat{u}_\tau^\top \hat{w}_{\mathrm{cold}} \le \kappa$ holds at every step after $p_{\mathrm{cold}} B$, we obtain $\tilde{\ell}_{\mathrm{cold}}(T) = 0$ alongside $\tilde{\ell}_{\mathrm{hot}}(T) \le -K \beta_{\min} \gamma_{\mathrm{hot}} \to -\infty$ as $K \to \infty$.
\end{proof}

\subsection{Proof of \texorpdfstring{\cref{thm:equivalence}}{Theorem 3.3}: Streaming Equivalence and Error Bound}
\label{app:proof_equivalence}

\begin{proof}
We first verify exact streaming equivalence and irreversible removal, then bound single-layer Soft-to-Hard output error.

\paragraph{Equivalence and Irreversibility.}
Incremental updates match parallel training scans identically and make threshold removal permanent.
Initializing $\tilde{\ell}_{h,p}(pB) = 0$ upon page completion and updating $\tilde{\ell}_{h,p}(t) = \tilde{\ell}_{h,p}(t-1) - \Delta E_{h,t,p}$ computes the exact parallel prefix sum up to floating-point associativity.
Because $\Delta E_{h,\tau,p} \ge 0$, every $\tilde{\ell}_{h,p}(t)$ and its head maximum $\max_h \tilde{\ell}_{h,p}(t)$ are monotonically non-increasing in $t$.
Once a completed page enters $D_t = \{p < \lceil t/B \rceil : \max_h \tilde{\ell}_{h,p}(t) < \ln \varepsilon\}$, it satisfies $\tilde{\ell}_{h,p}(\tau) < \ln \varepsilon$ across every key--value head for all $\tau \ge t$.
Physical removal is therefore irreversible and keeps active KV memory and per-step attention compute (including the current incomplete page) within $O(P_{\mathrm{act}}(t) + 1)$ pages at fixed $(B, d)$.

\paragraph{Single-Layer Error Bound.}
Without watermark eviction under matched rotary phases, removing $D_t$ perturbs single-layer attention output by $O(\varepsilon)$ at fixed horizon $t$.
Fix any head $h$ and horizon $t$, and define evicted token indices $I_{\mathrm{dead}} = \bigcup_{p \in D_t} I_p$ alongside scaled logits $s_{t,i} = q_t^\top k_i / \sqrt{d}$.
Let $Z_t = \sum_{i=1}^t \exp(\tilde{\ell}_{h,\lceil i/B \rceil}(t)) e^{s_{t,i}}$ be the Soft Read normalizer, $p_{t,i} = \exp(\tilde{\ell}_{h,\lceil i/B \rceil}(t)) e^{s_{t,i}} / Z_t$ be the Soft Read weights, and $\alpha_t = \sum_{j \in I_{\mathrm{dead}}} p_{t,j}$ be the evicted probability mass.
Because the current token $i = t$ sits in the untouched active page ($\tilde{\ell}_{h,\lceil t/B \rceil}(t) = 0$), we have $t \notin I_{\mathrm{dead}}$ with $Z_t \ge e^{s_{t,t}}$ and $\alpha_t < 1$.
Physical eviction renormalizes surviving weights to $\tilde{p}_{t,i} = p_{t,i} / (1 - \alpha_t)$ and yields
\[
  \|o_t - \tilde{o}_t\|_2 = \left\|\sum_{j \in I_{\mathrm{dead}}} p_{t,j}(v_j - \tilde{o}_t)\right\|_2 \le 2 \alpha_t \max_{i \le t} \|v_i\|_2.
\]
If $I_{\mathrm{dead}} = \emptyset$, then $\alpha_t = 0$ and $o_t = \tilde{o}_t$.
Otherwise let $M_t = \max_{j \in I_{\mathrm{dead}}}(s_{t,j} - s_{t,t})$, which is uniformly bounded in $t$ under QK-RMSNorm.
Combining $Z_t \ge e^{s_{t,t}}$ with $\exp(\tilde{\ell}_{h,\lceil j/B \rceil}(t)) < \varepsilon$ on $I_{\mathrm{dead}}$ yields $\alpha_t < |I_{\mathrm{dead}}| e^{M_t} \varepsilon$ and thus $\|o_t - \tilde{o}_t\|_2 \le 2 |I_{\mathrm{dead}}| e^{M_t} \max_{i \le t}\|v_i\|_2\,\varepsilon = O(\varepsilon)$ as $\varepsilon \to 0$.
Summing over heads through the bounded output projection preserves $O(\varepsilon)$ single-layer error, whereas watermark eviction and Survival-Time RoPE phase reindexing operate outside this bound to enforce strict $O(1)$ memory and contiguous rotary distances.
\end{proof}

\subsection{Proof of \texorpdfstring{\cref{prop:scaling}}{Proposition 3.4}: Test-Time Compute Scaling under Bounded Active State}
\label{app:proof_scaling}

\begin{proof}
Assume both append-only and bounded-state decoding follow the residual error power law $e(T) = c_0 T^{-\beta_{\mathrm{reason}}}$ ($c_0, \beta_{\mathrm{reason}} > 0$) whenever task-sufficient causal state is retained within the active pool.
During autoregressive decoding, each step $t \in \{1, \dots, T\}$ reads model weights ($C_{\mathrm{weight}}$ bytes) and active sequence-state entries ($C_{\mathrm{slot}} \cdot |S_{\mathrm{alive}}(t)|$ bytes).

\paragraph{Append-Only Scaling.}
Under append-only full attention, quadratic state reads halve the asymptotic log-scaling slope before hitting memory exhaustion.
Since $|S_{\mathrm{alive}}(t)| = t$, cumulative HBM traffic is
\[
  F_{\mathrm{TF}}(T) = \sum_{t=1}^T \bigl(C_{\mathrm{weight}} + C_{\mathrm{slot}} t\bigr) = C_{\mathrm{weight}} T + \frac{1}{2} C_{\mathrm{slot}} T(T + 1).
\]
Define the crossover horizon $T_{\mathrm{cross}} = 2 C_{\mathrm{weight}} / C_{\mathrm{slot}}$.
For $T \gg T_{\mathrm{cross}}$, quadratic state traffic dominates: $F_{\mathrm{TF}}(T) = \frac{1}{2} C_{\mathrm{slot}} T^2 \bigl(1 + O(T_{\mathrm{cross}}/T)\bigr)$, so inverting for $T$ gives $T(F) = \sqrt{2 F / C_{\mathrm{slot}}}\,\bigl(1 + o(1)\bigr)$.
Substituting into $e(T)$ yields $e_{\mathrm{TF}}(F) = \Theta\bigl(F^{-\frac{1}{2}\beta_{\mathrm{reason}}}\bigr)$ and thus
\[
  -\frac{\log e_{\mathrm{TF}}(F)}{\log F} \xrightarrow{T \to \infty} \frac{1}{2}\beta_{\mathrm{reason}}.
\]
Moreover, once $C_{\mathrm{slot}} T$ reaches device HBM capacity $B_{\mathrm{VRAM}}$, decoding halts at a hard out-of-memory ceiling.

\paragraph{Bounded-State Scaling.}
Under constant-memory erasure, linear traffic preserves the full $\beta_{\mathrm{reason}}$ log-scaling slope without memory exhaustion.
Let $\mathcal{S}_t$ denote the reachable set of task-sufficient causal states at step $t$ and let $B_{\mathrm{pool}}$ denote the active pool capacity in bits.
Whenever $\log_2 |\mathcal{S}_t| \le B_{\mathrm{pool}}$ for worst-case lossless storage (or with bounded failure probability under average-case entropy), selective erasure maintains $|S_{\mathrm{alive}}(t)| \le C_{\max} = O(1)$ and bounds cumulative traffic by
\[
  C_{\mathrm{weight}} T \le F_{\mathrm{DS}}(T) \le \bigl(C_{\mathrm{weight}} + C_{\mathrm{slot}} C_{\max}\bigr) T = \Theta(T).
\]
Hence $T(F) = \Theta(F)$ and $e_{\mathrm{DS}}(F) = \Theta(F^{-\beta_{\mathrm{reason}}})$, yielding $-\frac{\log e_{\mathrm{DS}}(F)}{\log F} \to \beta_{\mathrm{reason}}$, strictly twice the append-only slope.
\end{proof}

\FloatBarrier
\section{Matched-Backbone Dimensions and Experimental Settings}
\label{app:configs}

This appendix details matched-backbone dimensions (\cref{app:iso_param}) alongside experimental settings for synthetic tasks (\cref{app:synth_setup}), native pretraining (\cref{app:pretrain_setup}), and Qwen3.5-9B adaptation (\cref{app:9b_setup}).

\subsection{Architecture Dimensions Across All Four Scales}
\label{app:iso_param}

All models within each evaluation scale share identical backbone dimensions and SwiGLU intermediate width $D_{\mathrm{ff}}$ without feed-forward reductions (\cref{tab:app_iso_params}).
Adding Delta-Softmax erasure modules adds fewer than $4\%$ control parameters in native pretraining ($+3.85\%$ at $125\text{M}$ and $+3.81\%$ at $345\text{M}$, compared with $+15.28\%$--$+26.38\%$ for Gated DeltaNet) and adds under $1\%$ over $3{:}1$ Gated DeltaNet-H.
On frozen Qwen3.5-9B, Zero-LoRA freezes all $8.95\text{B}$ backbone parameters and trains only $33.96\text{M}$ ($+0.38\%$) erasure parameters across the eight full-attention layers ($d_e = 128$).

\begin{table}[!htb]
  \caption{\textbf{Exact matched-backbone dimensions and parameter counts across all four evaluation scales.} Synthetic models use tied $512$-vocabulary embeddings, while native pretraining models share untied Mistral $32\text{K}$ SentencePiece embeddings (\texttt{fla-hub/transformer-1.3B-100B}). For $3{:}1$ hybrids, $L$ reports total (GDN$+$Attn) layers and $H_q / H_k$ lists GDN heads alongside attention $H_q{:}H_k$ (Qwen3.5-9B GDN uses $16$ key and $32$ value heads). Synthetic and pretraining models are $100\%$ trainable, whereas Qwen3.5-9B-DeltaSoftmax freezes $100\%$ of the backbone.}
  \label{tab:app_iso_params}
  \begin{center}
    \begin{small}
      \setlength{\tabcolsep}{2.6pt}
      \begin{tabular}{llccccccr}
        \toprule
        \textbf{Scale} & \textbf{Model}                             & \textbf{$L$} & \textbf{$D$} & \textbf{$H_q / H_k$}             & \textbf{$d$} & \textbf{$D_{\mathrm{ff}}$} & \textbf{Total / Trainable}       & \textbf{$\Delta$Params} \\
        \midrule
        \multirow{5}{*}{Synth.}
                       & Transformer++ (RoPE / NoPE)                & 2            & 128          & $4 / 4$                          & 32           & 384                        & 492,288                          & $0.00\%$                \\
                       & FoX                                        & 2            & 128          & $4 / 4$                          & 32           & 384                        & 493,704                          & $+0.29\%$               \\
                       & Differential Transformer                   & 2            & 128          & $4 / 4$                          & 32           & 384                        & 492,416                          & $+0.03\%$               \\
                       & Gated DeltaNet ($2.0\times V$)             & 2            & 128          & $2\text{ GDN}$                   & 32           & 384                        & 495,368                          & $+0.63\%$               \\
        \rowcolor{oursrow}
                       & \textbf{Delta-Softmax ($d_e = 32$)}        & 2            & 128          & $4 / 4$                          & 32           & 384                        & \textbf{560,416}                 & $+13.84\%$              \\
        \midrule
        \multirow{5}{*}{$125\text{M}$}
                       & Transformer++                              & 12           & 768          & $12 / 4$                         & 64           & 2,048                      & 124,670,208                      & $0.00\%$                \\
                       & Gated DeltaNet ($2.0\times V$)             & 12           & 768          & $4\text{ GDN}$                   & 128          & 2,048                      & 143,718,240                      & $+15.28\%$              \\
                       & Gated DeltaNet-H (3:1)                     & 12 (9+3)     & 768          & $4\text{ GDN} / 12{:}4$          & 128 / 64     & 2,048                      & 138,956,232                      & $+11.46\%$              \\
        \rowcolor{oursrow}
                       & \textbf{Delta-Softmax ($B \in \{1, 16\}$)} & 12           & 768          & $12 / 4$                         & 64           & 2,048                      & \textbf{129,468,864}             & $+3.85\%$               \\
        \rowcolor{oursrow}
                       & \textbf{Delta-Softmax-H (3:1)}             & 12 (9+3)     & 768          & $4\text{ GDN} / 12{:}4$          & 128 / 64     & 2,048                      & \textbf{140,155,896}             & $+12.42\%$              \\
        \midrule
        \multirow{5}{*}{$345\text{M}$}
                       & Transformer++                              & 24           & 1,024        & $16 / 4$                         & 64           & 2,816                      & 336,121,856                      & $0.00\%$                \\
                       & Gated DeltaNet ($2.0\times V$)             & 24           & 1,024        & $6\text{ GDN}$                   & 128          & 2,816                      & 424,795,424                      & $+26.38\%$              \\
                       & Gated DeltaNet-H (3:1)                     & 24 (18+6)    & 1,024        & $6\text{ GDN} / 16{:}4$          & 128 / 64     & 2,816                      & 402,627,032                      & $+19.79\%$              \\
        \rowcolor{oursrow}
                       & \textbf{Delta-Softmax ($B = 16$)}          & 24           & 1,024        & $16 / 4$                         & 64           & 2,816                      & \textbf{348,914,048}             & $+3.81\%$               \\
        \rowcolor{oursrow}
                       & \textbf{Delta-Softmax-H (3:1)}             & 24 (18+6)    & 1,024        & $6\text{ GDN} / 16{:}4$          & 128 / 64     & 2,816                      & \textbf{405,825,080}             & $+20.74\%$              \\
        \midrule
        \rowcolor{oursrow}
        $9\text{B}$    & \textbf{Qwen3.5-9B-DeltaSoftmax (Frozen)}  & 32 (24+8)    & 4,096        & $16{:}32\text{ GDN} / 16{:}4$    & 128 / 256    & 12,288                     & $8.99\text{B}$ / \textbf{33.96M} & $+0.38\%$               \\
        \bottomrule
      \end{tabular}
    \end{small}
  \end{center}
\end{table}

\FloatBarrier
\subsection{Synthetic Benchmark Specifications and Schedules}
\label{app:synth_setup}

\definecolor{pillkeep}{HTML}{E6F2EC}
\definecolor{pillerase}{HTML}{FBEDE6}
\definecolor{pillupdate}{HTML}{EDF3FA}
\definecolor{pillfill}{HTML}{F1F3F6}
\newcommand{\tokpill}[2]{\setlength{\fboxsep}{2.2pt}\colorbox{#1}{\strut\footnotesize #2}}

\begin{table}[!htb]
  \caption{\textbf{Token-stream grammars, sequence lengths, and per-regime training schedules of the two synthetic benchmarks.} Green spans denote persistent state that must be retained, and red spans denote overwritten or aborted blocks targeted for physical erasure. Gray spans denote distractor fillers, while blue spans denote latest bindings and query prompts predicting target answers ($v^*$).}
  \label{tab:app_synth_grammar}
  \begin{center}
    \begin{small}
      \renewcommand{\arraystretch}{1.28}
      \begin{tabular}{>{\raggedright\arraybackslash}p{0.96\textwidth}}
        \toprule
        \textbf{(a) MQAR-Overwrite Stream} \quad ($K/2$ cold + $K/2$ hot keys; total length $L(K, m) = m(1 + 12K)$ for $m \in \{1, 4, 8\}$)      \\[2pt]
        \tokpill{pillfill}{\texttt{BOS}} $\;\to\;$
        $\underbrace{\text{\tokpill{pillkeep}{\texttt{SET} $k_c$ $v_c$}} \;\; \text{\tokpill{pillerase}{\texttt{SET} $k_h$ $v_0$}} \;\cdots}_{\text{co-aged writes ($3K$ tok)}}$
        $\;\to\;$
        $\underbrace{2m\text{ rounds}\bigl[\text{\tokpill{pillfill}{\texttt{fill}$_m$}}\;\text{\tokpill{pillerase}{\texttt{SET} $k_h$ $v_r$}}\bigr]}_{\text{hot overwrites ($m(m{+}3)K$ tok)}}$
        $\;\to\;$                                                                                                                                \\[12pt]
        \tokpill{pillfill}{tail filler}
        $\;\to\;$
        $\underbrace{\text{\tokpill{pillupdate}{\texttt{QRY} $k_q$}}\;\xrightarrow{\text{pred.}}\;\mathbf{v^*}}_{\text{$K$ queries ($3K$ tok)}}$ \\[14pt]
        \midrule
        \textbf{(b) Scoped Scratchpad Stream} \quad ($N_c = 12m$ four-token clauses for $m \in \{1, 4\}$; total length $4N_c + 2$)               \\[2pt]
        $\underbrace{\text{\tokpill{pillkeep}{\texttt{OPEN} $s_0$ $v_0$ \texttt{COMMIT}}}\;\cdots}_{\text{$4$ init clauses ($16$ tok)}}$
        $\;\to\;$
        $\underbrace{\text{\tokpill{pillerase}{\texttt{OPEN} $s$ $v'$ \texttt{ABORT}}}\;\text{($0.6$, rollback)} \;\text{or}\; \text{\tokpill{pillupdate}{\texttt{OPEN} $s$ $v'$ \texttt{COMMIT}}}\;\text{($0.4$, update)}}_{\text{$N_c - 4$ draft clauses ($4$ tok each)}}$
        $\;\to\;$
        $\underbrace{\text{\tokpill{pillupdate}{$s_q$}}\;\xrightarrow{\text{pred.}}\;\mathbf{v^*}}_{\text{query ($2$ tok)}}$                     \\[12pt]
      \end{tabular}
      \renewcommand{\arraystretch}{1.10}
      \setlength{\tabcolsep}{1.8pt}
      \begin{tabular}{lcccccc}
        \midrule
        \textbf{Task \& Regime}                & \textbf{Values} & \textbf{$1\times$ / $4\times$ / $8\times$ Len.} & \textbf{Answers}   & \textbf{Steps} & \textbf{$B$} & \textbf{Tail ($\lambda_{\mathrm{budget}},\, r_{\mathrm{target}}$)} \\
        \midrule
        MQAR-Overwrite ($K{=}32$, sub-rank)    & 64 (1.6\%)      & 385 / 1,540 / 3,080                             & 16 cold + 16 hot   & 3,200          & 1            & Last 68\% (0.065, $\ge 0.08$)                                      \\
        MQAR-Overwrite ($K{=}128$, full-rank)  & 64 (1.6\%)      & 1,537 / 6,148 / 12,296                          & 64 cold + 64 hot   & 3,400          & 1            & Last 68\% (0.065, $\ge 0.08$)                                      \\
        MQAR-Overwrite ($K{=}256$, super-rank) & 64 (1.6\%)      & 3,073 / 12,292 / 24,584                         & 128 cold + 128 hot & 3,600          & 1            & Last 68\% (0.065, $\ge 0.08$)                                      \\
        Scoped Scratchpad (4-tok, 4 slots)     & 28 (3.6\%)      & 50 / 194 / --                                   & 1 final slot       & 3,600          & 4            & Last 28\% (0.05, 0.35)                                             \\
        \bottomrule
      \end{tabular}
    \end{small}
  \end{center}
\end{table}

\paragraph{MQAR-Overwrite.}
MQAR-Overwrite embeds write-once recall (Cold keys) and globally co-aged key overwriting (Hot keys) inside one sequence (\cref{tab:app_synth_grammar}a).
The initial write phase randomly interleaves all $K$ keys ($K/2$ cold and $K/2$ hot) across $3K$ tokens so cold and hot keys share the same age distribution.
At multiplier $m \in \{1, 4, 8\}$, the stream runs $2m$ shuffled overwrite rounds over hot keys separated by $m$-token fillers, scaling total length to $m(1 + 12K)$ tokens before the $K$ final queries.

\paragraph{Scoped Scratchpad.}
Scoped Scratchpad tests physical rollback of aborted four-token update clauses (\cref{tab:app_synth_grammar}b).
Four initial clauses populate all $4$ state slots ($16$ tokens total).
Each subsequent clause proposes $v' \ne v_{\mathrm{cur}}[s]$ and closes with \texttt{COMMIT} ($40\%$ update) or \texttt{ABORT} ($60\%$ rollback targeting physical erasure).

\paragraph{Baselines and Selection.}
All seven architectures share one seed grid and selection rule using official upstream code (\cref{tab:app_synth_grammar}).
External baselines use \texttt{fla} (Transformer++, FoX, and Gated DeltaNet) and HuggingFace \texttt{transformers} (Differential Transformer).
Each runs three seeds ($42$--$44$) over $\{0.5, 1.0, 2.0\}\times 10^{-3}$ and selects by $1\times$ validation accuracy.

\paragraph{Symmetric Recall Warmup.}
On MQAR-Overwrite, every architecture completes a symmetric recall warmup before entering the main co-aged overwriting schedule (\cref{tab:app_synth_grammar} lists main-phase steps).
Warmup runs one stage at $K = 32$ and two symmetric stages at $K \in \{128, 256\}$ ($4$ active keys from a $16$-key pool followed by $16$ active keys across all $K$ keys).
Capping warmup at each regime's main-phase step budget ($3{,}200$--$3{,}600$ steps) prevents vocabulary-sparsity stalls equally across all models.

\paragraph{Synthetic Erasure Settings.}
Synthetic Delta-Softmax runs pair unclipped write gates and a fixed margin floor with spherical whitening and a late-stage smooth budget tail (\cref{tab:app_synth_grammar}).
Across all synthetic regimes, the operator sets $\gamma_{\min} = 0$ and uses a learnable margin floored at $0.31$ (initialized at $0.35$ without quantile EMA).
Training adds covariance whitening ($\lambda_{\mathrm{cold}} = 0.02$) and smooth budget parameters $(\varepsilon_{\mathrm{train}}, \delta_b, \tau_b) = (10^{-4}, 1.5, 2.0)$.
On MQAR-Overwrite, the budget penalty ($\lambda_{\mathrm{budget}} = 0.065$) activates over the last $68\%$ of main steps with a dynamic retention floor ($\ge 0.08$) scaled to active keys.
On Scoped Scratchpad, we evaluate both the soft budget tail $(0.05, 0.35)$ over the last $28\%$ of steps and a no-budget control ($\lambda_{\mathrm{budget}} = 0$).

\paragraph{Positional Encodings.}
Synthetic evaluation preserves each baseline's upstream positional encoding while testing key-selective erasure without RoPE.
Transformer++ and Differential Transformer retain RoPE.
Transformer++ (NoPE), FoX, and Gated DeltaNet instead run without RoPE.
Synthetic Delta-Softmax and its $\kappa \equiv 0$ ablation likewise omit RoPE so length extrapolation depends solely on key-selective erasure.

\paragraph{Single-Checkpoint Hard Evict.}
Each trained synthetic Delta-Softmax checkpoint is evaluated under both Soft Read and streaming Hard Evict ($\varepsilon = 10^{-4}$) without retuning.
Page granularity matches task unit structure ($B = 1$ for single-token MQAR writes and $B = 4$ for four-token Scratchpad clauses), in contrast to hardware-aligned $B = 16$ pages in language models.

\FloatBarrier
\subsection{Native Pretraining Setup at $125\text{M}$ and $345\text{M}$ Scales}
\label{app:pretrain_setup}

\paragraph{Tokenization and BPB.}
All $125\text{M}$ and $345\text{M}$ models share the same tokenizer and byte-normalized validation metric over disjoint FineWeb-Edu splits (\cref{tab:app_pretrain_hparams}).
Every architecture tokenizes text with the upstream \texttt{fla} Mistral $32\text{K}$ SentencePiece vocabulary (\texttt{fla-hub/transformer-1.3B-100B}).
Packed $4\text{K}$ validation concatenates unseen documents separated by BOS delimiters that contribute $0$ source bytes to the $2{,}096{,}640$ predicted target tokens.
The resulting $125\text{M}$ and $345\text{M}$ validation shards span $9{,}084{,}774$ and $8{,}930{,}647$ UTF-8 bytes, converting token negative log-likelihood into Bits-Per-Byte via $\mathrm{BPB} = \mathrm{NLL} \cdot N_{\mathrm{tok}} / (N_{\mathrm{byte}} \ln 2)$.

\paragraph{Baselines and Alignment.}
Matched-backbone pretraining runs official upstream baseline code under one shared optimization schedule and aligned loss kernels (\cref{tab:app_pretrain_hparams}).
External baselines invoke official \texttt{fla} implementations for Transformer++, Gated DeltaNet, and Gated DeltaNet-H.
All $345\text{M}$ runs align fused linear cross-entropy across architectures, while $125\text{M}$ Transformer++ uses fused token cross-entropy.

\paragraph{Training Positional Encoding.}
All attention layers train with $4\text{K}$ RoPE ($\theta = 10{,}000$) under Soft Read, whereas Gated DeltaNet layers omit positional embeddings.
Because Soft Read retains all pages during training, Survival-Time RoPE (\cref{eq:surv_rope}) reduces identically to contiguous wall-clock positions ($t_{\mathrm{surv}} \equiv t$).

\paragraph{Hard-Evict Evaluation.}
Delta-Softmax and Delta-Softmax-H evaluate a single trained checkpoint under streaming Hard Evict.
At inference, both models switch from training-time Soft Read to threshold removal ($\varepsilon = 0.01$) paired with contiguous Survival-Time RoPE (\cref{eq:surv_rope}).
The same checkpoint and cutoff apply uniformly across all perplexity, zero-shot, and RULER suites.

\begin{table}[!htb]
  \caption{\textbf{Native pretraining optimization, erasure hyperparameters, and evaluation settings at $125\text{M}$ and $345\text{M}$ scales.} Training and validation use strictly disjoint parquet shards from FineWeb-Edu (\texttt{sample/10BT}) under the Mistral $32\text{K}$ tokenizer with zero overlap; downstream LM and eight zero-shot commonsense tasks run on full official splits via lm-eval-harness.}
  \label{tab:app_pretrain_hparams}
  \begin{center}
    \begin{small}
      \setlength{\tabcolsep}{2.6pt}
      \begin{tabular}{llcc}
        \toprule
        \textbf{Category} & \textbf{Setting / Hyperparameter}                                & \textbf{$125\text{M}$ ($12\text{L},\, D_{\mathrm{ff}}{=}2{,}048$)} & \textbf{$345\text{M}$ ($24\text{L},\, D_{\mathrm{ff}}{=}2{,}816$)} \\
        \midrule
        \multirow{7}{*}{Optimization}
                          & Training corpus / Sequence length                                & FineWeb-Edu / 4,096                                                & FineWeb-Edu / 4,096                                                \\
                          & Tokenizer                                                        & Mistral $32\text{K}$ SentencePiece                                 & Mistral $32\text{K}$ SentencePiece                                 \\
                          & Tokens per step                                                  & 524,288                                                            & 524,288                                                            \\
                          & Total tokens                                                     & 2.15B                                                              & 7.52B                                                              \\
                          & Total steps (warmup)                                             & 4,096 (400)                                                        & 14,336 (1,024)                                                     \\
                          & Optimizer (weight decay)                                         & AdamW (0.1)                                                        & AdamW (0.1)                                                        \\
                          & Learning rate (cosine min)                                       & $4{\times}10^{-4}$ ($0.1\times$)                                   & $4{\times}10^{-4}$ ($0.1\times$)                                   \\
        \midrule
        \multirow{4}{*}{Sparsity}
                          & Main phase ($\lambda_{\mathrm{budget}} = 0$)                     & Steps 1--3,584 (87.5\%)                                            & Steps 1--13,312 (92.9\%)                                           \\
                          & Final decay phase ($\lambda_{\mathrm{budget}} = 0.05$)           & Steps 3,585--4,096 (12.5\%)                                        & Steps 13,313--14,336 (7.1\%)                                       \\
                          & Retention ceiling $r_{\mathrm{target}}$                          & 0.50                                                               & 0.50                                                               \\
                          & Smooth budget $(\varepsilon_{\mathrm{train}}, \delta_b, \tau_b)$ & $(10^{-4}, 1.5, 2.0)$                                              & $(10^{-4}, 1.5, 2.0)$                                              \\
        \midrule
        \multirow{5}{*}{Erasure \& Pos.}
                          & Positional encoding (Attn / GDN)                                 & Survival-Time RoPE ($\theta{=}10^4$) / None                        & Survival-Time RoPE ($\theta{=}10^4$) / None                        \\
                          & Whitening weight $\lambda_{\mathrm{cold}}$                       & 0.02                                                               & 0.02                                                               \\
                          & Margin floor $(q, \Delta_{\mathrm{nl}}, \eta)$ (clamp)           & $(0.99, 64, 0.05)$ ($[0.08, 0.55]$)                                & $(0.99, 64, 0.05)$ ($[0.08, 0.55]$)                                \\
                          & Erasure dim $d_e$ / Page size $B$                                & 64 / $\{1, 16\}$                                                   & 64 / 16                                                            \\
                          & Write floor $\gamma_{\min}$ / Hard Evict $\varepsilon$           & 0.0 / 0.01                                                         & 0.0 / 0.01                                                         \\
        \midrule
        \multirow{5}{*}{Data \& Eval}
                          & Train / val shards (\texttt{sample/10BT})                        & 000--003 / 004                                                     & 000--012 / 013                                                     \\
                          & FineWeb-Edu val (packed 4K)                                      & 512 seqs (2,096,640 tok; 9,084,774 B)                              & 512 seqs (2,096,640 tok; 8,930,647 B)                              \\
                          & PG19 test PPL (half-stride 4K / 16K)                             & --                                                                 & 100 books (11,128,239 tok)                                         \\
                          & WikiText-2, LAMBADA, 8 zero-shot                                 & --                                                                 & Full splits (\texttt{limit=None})                                  \\
                          & RULER (S-NIAH 1--3, MK-NIAH-1)                                   & --                                                                 & 500 prompts / subtask \& len.                                      \\
        \bottomrule
      \end{tabular}
    \end{small}
  \end{center}
\end{table}

\FloatBarrier
\subsection{Qwen3.5-9B Implementation and Adaptation Scheme}
\label{app:9b_setup}

\paragraph{Prompt Bank Composition.}
Both adaptation stages discard all third-party assistant outputs and train strictly on self-generated rollouts from a $2{,}000$-prompt open-source bank (\cref{tab:app_9b_hparams}).
Short-horizon reasoning and tool-use prompts ($60\%$ token share) combine Open-MOPD-Data math/code/instruction prompts with Apache-2.0 Hermes-Function-Calling-v1 prompts.
Long-context prompts ($40\%$ share) add Apache-2.0 DocQA-RL-1.6K multi-hop QA (mean $11.9\text{K}$ tokens) and CC-BY-4.0 SWE-rebench-openhands multi-edit trajectories ($\ge 3$ edits per file; $27.5\text{K}$--$52.2\text{K}$ tokens).

\paragraph{Contamination Audit.}
Source filtering and $13$-gram screening verify that the $2{,}000$-prompt bank is disjoint from all seven evaluation suites.
Screening covers all five EvalScope suites (GPQA-Diamond; HMMT Feb25 and Nov25; IFEval and IFBench) plus LongBench v2 and RULER QA.
Exact and $\ge 50\%$ matches are zero; rare $13$-gram hits reflect standard prompts.

\paragraph{Stage-1 Distillation Execution.}
Stage~1 trains all $33.96\text{M}$ Zero-LoRA parameters (\cref{app:param_details,app:zero_lora_method}) via chunked exact reverse-KL distillation and staged online erasure (\cref{tab:app_9b_hparams}).
To avoid materializing full $248\text{K}$-vocabulary logits across $64\text{K}$ tokens simultaneously, teacher hidden states offload to host memory and exact reverse-KL (\cref{eq:zero_lora_distill}) evaluates in $512$-token chunks.
Training warms up under Soft Read while $\kappa_h^{\mathrm{adapt}}$ calibrates, then enables online threshold removal under a $1{,}024$-page ceiling with a reduced $\lambda_{\mathrm{budget}}$.

\paragraph{Stage-2 and Baselines.}
Stage~2 RLSE warm-starts from Stage~1 to calibrate write gates under real pool congestion so one $130\text{ MB}$ checkpoint deploys across arbitrary runtime budgets (\cref{tab:app_9b_hparams}).
It resets $b_\gamma \gets 0.0$ and filters the bank to the $613$ prompts with $\ge 4{,}096$ tokens so every update exercises multi-page eviction (\cref{eq:stage2_ppo,eq:teacher_attn_loss}).
By contrast, the GRPO-only baseline trains $120$ single-clip steps from Stage~1 while omitting $\mathcal{L}_{\mathrm{attn}}$ alongside write-bias reset and dynamic capacity sampling.

\paragraph{Harnesses and Hardware.}
All $9\text{B}$ evaluations run in BF16 on standardized harnesses using NVIDIA A800-80GB and RTX PRO 6000 GPUs (\cref{tab:app_9b_hparams}).
Reasoning tasks and LongBench v2 ($128\text{K}$ head/tail truncation plus $32\text{K}$ CoT) run EvalScope~\texttt{1.15.1}, while full $500$-prompt RULER runs \texttt{lm-eval}~\texttt{0.4.13} in non-thinking mode.
Uncapped $9\text{B}$ suites and $640\text{ MB}$ $128\text{K}$ / HMMT runs execute on RTX PRO 6000, while remaining runs execute on A800-80GB (prefill chunks $2{,}048$ for fixed pools; $512$ for full memory and $256\text{K}$ profiling).

\paragraph{Byte-Level Budget Parity.}
Fixed-memory comparisons count full attention-pool bytes conservatively against Delta-Softmax.
StreamingLLM budgets pure KV storage ($65{,}536\text{ B/page}$) whereas Qwen3.5-9B-DeltaSoftmax includes erasure metadata ($67{,}616\text{ B/page}$), giving StreamingLLM $+3.2\%$ more logical token slots at matched memory caps.

\begin{table}[!htb]
  \caption{\textbf{Qwen3.5-9B Zero-LoRA configuration and two-stage adaptation hyperparameters.} Stage 1 learns key-selective self-erasure via budgeted on-policy self-distillation, and Stage 2 calibrates write gates under stochastic pool congestion so one $130\text{ MB}$ checkpoint deploys across arbitrary runtime budgets.}
  \label{tab:app_9b_hparams}
  \begin{center}
    \begin{small}
      \setlength{\tabcolsep}{5.5pt}
      \begin{tabular}{llc}
        \toprule
        \textbf{Category} & \textbf{Setting / Hyperparameter}                                                                                                                 & \textbf{Qwen3.5-9B-DeltaSoftmax (Frozen)}                                  \\
        \midrule
        \multirow{6}{*}{Module \& Pool}
                          & Attached layers / Erasure dim $d_e$ / Page size $B$                                                                                               & 8 full-attn ($H_q{=}16, H_k{=}4$) / 128 / 16                               \\
                          & Trainable params / Checkpoint size                                                                                                                & 33.96M (4.24M/layer, $+0.38\%$) / 130 MB FP32                              \\
                          & Write-gate floor $\gamma_{\min}$ / Hard Evict cutoff $\varepsilon$                                                                                & 0.15 / 0.01                                                                \\
                          & Protected sink / recent pages per layer                                                                                                           & 4 / 16                                                                     \\
                          & Margin floor $(q, \Delta_{\mathrm{nl}}, \eta)$                                                                                                    & $(0.99, 128, 0.10)$, clamped to $[0.08, 0.58]$                             \\
                          & Attention positional encoding                                                                                                                     & Survival-Time RoPE (frozen $\theta{=}10^7$, 25\% partial)                  \\
        \midrule
        \multirow{9}{*}{Stage 1 (OPD)}
                          & Short prompts ($1{,}200$, $60\%$ share)                                                                                                           & Open-MOPD-Data (1,000) + Hermes-FC (200)                                   \\
                          & Long prompts ($800$, $40\%$ share)                                                                                                                & DocQA-RL-1.6K (500) + SWE-rebench (300)                                    \\
                          & Rollout source / Max packed length                                                                                                                & $100\%$ on-policy student / 65,536                                         \\
                          & Erasure-rate initialization $(b_\beta, g)$                                                                                                        & $(-4.5, 4.0)$                                                              \\
                          & Total steps (Soft-Read warmup) / Rollout refresh                                                                                                  & 400 (100) / every 12 steps                                                 \\
                          & Reverse-KL computation / Whitening $\lambda_{\mathrm{cold}}$                                                                                      & Exact chunked 248K vocab / 0.05                                            \\
                          & Target $N_{\mathrm{target}}$ (loose cap) / $\lambda_{\mathrm{budget}}$                                                                            & 12,288 tok (768p; cap 1,024) / $0.05 \to 5{\times}10^{-3}$                 \\
                          & Gate openness $(\gamma_{\mathrm{open}}, \lambda_{\mathrm{open}})$ / Turn-end carrier                                                              & $(0.60, 0.05)$ / $\beta_\tau \ge 16$ (\texttt{<|im\_end|>})                \\
                          & Trainable parameters / Learning rate                                                                                                              & Full $\theta_E$ (33.96M) / $2{\times}10^{-4}$                              \\
        \midrule
        \multirow{7}{*}{Stage 2 (RLSE)}
                          & RLSE corpus ($613$ prompts $\ge 4\text{K}$ tok)                                                                                                   & DocQA-RL-1.6K (313) + SWE-rebench (300)                                    \\
                          & Locked parameters / Write-bias reset                                                                                                              & $(W_E^q, W_E^k), \kappa_h^{\mathrm{adapt}}$ locked / $b_\gamma \gets 0.0$  \\
                          & Steps $\times$ PPO epochs ($G$)                                                                                                                   & $140 \times 2$ ($G{=}4$)                                                   \\
                          & Write-gate learning rate (rate \& margin multiplier)                                                                                              & $8{\times}10^{-5}$ ($0.25\times$)                                          \\
                          & Sampled retention ratio / Max pages per layer $C_{\mathrm{cap}}$                                                                                  & $\mathrm{Uniform}(0.35, 0.55)$ / 1,024                                     \\
                          & PPO $(\epsilon, c_{\mathrm{dual}}, q_{\mathrm{ent}})$ / $(\tau_{\mathrm{ev}}, \alpha_{\mathrm{ans}}, \tau_{\mathrm{spike}}, \beta_{\mathrm{KL}})$ & $(0.20, 3.0, 0.80)$ / $(0.25, 4.0, -1.5, 0.02)$                            \\
                          & Teacher-attention $(\lambda_{\mathrm{attn}}, \alpha_+, \alpha_-, \gamma_{\mathrm{fill}})$                                                         & $(1.0, 0.25, 0.35, 0.80)$                                                  \\
        \midrule
        \multirow{2}{*}{Baseline \& Eval}
                          & GRPO-only Baseline                                                                                                                                & $\lambda_{\mathrm{attn}}{=}0$; 120 steps, single-clip, no $b_\gamma$ reset \\
                          & Harnesses / Precision                                                                                                                             & EvalScope \texttt{1.15.1}, \texttt{lm-eval} \texttt{0.4.13} / BF16         \\
        \bottomrule
      \end{tabular}
    \end{small}
  \end{center}
\end{table}

\FloatBarrier
\section{Additional Experimental Results and Gate Analysis}
\label{app:diagnostics}

This appendix details full-rank MQAR-Overwrite ($K = 128$), three-seed dispersions, and synthetic controls (\cref{app:synth_full}) alongside $345\text{M}$ pretraining breakdowns (\cref{app:345m_breakdown}).
We also report Qwen3.5-9B scaling (\cref{app:9b_scaling}), congestion and RULER diagnostics (\cref{app:9b_congestion}), and gate specialization (\cref{app:gate_specialization}).

\subsection{Full-Rank MQAR-Overwrite ($K = 128$) and Control Analyses}
\label{app:synth_full}

\paragraph{Full-Rank Boundary.}
On full-rank MQAR-Overwrite ($K = 128 = R_{\mathrm{tot}}$), Delta-Softmax is the only model that sustains high $8\times$ recall while discarding $87.5\%$ of pages (\cref{tab:app_k128}; three-seed SDs for \cref{tab:synthetic} appear in \cref{tab:app_synth_sds}).
Append-only and scalar-decay baselines fail past $1\times$ or fade cold keys: Transformer++ drops to $2.6\%$ at $8\times$, NoPE fails to converge ($0/3$), and FoX falls to $61.0\%$ cold recall.
At this matrix-rank boundary, fixed-rank Gated DeltaNet already aliases ($56.5\%$ overall; $16.2\%$ cold).
By contrast, Delta-Softmax converges $3/3$ and reaches $92.0\%$ overall ($93.0\% / 91.0\%$ cold/hot) under both Soft Read and Hard Evict ($12.5\%$ kept), whereas $\kappa \equiv 0$ stalls on one seed and drops to $51.4\%$.

\paragraph{Shuffle Invariance.}
Delta-Softmax resists positional shortcuts under randomized cross-round overwrite order across all $63$ saved MQAR-Overwrite checkpoints (\cref{tab:app_synth_posthoc}).
At $K = 256$ ($8\times$), cross-round shuffling shifts Delta-Softmax by only $-0.4\%$ ($97.0\%$ to $96.6\%$), compared with $-6.4\%$ for FoX and $-6.6\%$ for Gated DeltaNet.
The same stability holds at $K = 32$ and $K = 128$ ($-1.4\%$ and $-3.1\%$, vs.\ $-9.0\%$ for FoX at $K = 128$).

\paragraph{Pre-Query Retention.}
Delta-Softmax removes overwritten pages before any query arrives while preserving initial cold keys (\cref{tab:app_synth_posthoc}).
Across $K \in \{32, 128, 256\}$ at $8\times$, Hard Evict retains only $50.7\%$--$60.8\%$ of pages before the first query while holding $100.0\%$ Layer-1 cold-key survival across all $9$ checkpoints.
Disabling the margin ($\kappa \equiv 0$) breaks this zero-drift shield, cutting Layer-1 cold survival to $67.3\%$ ($K = 128$) and $66.8\%$ ($K = 256$).

\paragraph{Budget-Tail Ablation.}
On Scoped Scratchpad, adding the soft budget tail nearly halves retained clauses without hurting accuracy (\cref{tab:app_synth_sds}).
Without it ($\lambda_{\mathrm{budget}} = 0$), Delta-Softmax reaches $99.4\%$ under Soft Read and $99.2\%$ under Hard Evict while retaining $97.7\%$ of clauses.
Enabling the tail preserves $99.2\%$ accuracy while lowering retention to $54.4\%$, keeping $49.8\%$ of aborted vs.\ $60.1\%$ of committed clauses (earlier commits are overwritten across $4$ slots).

% AUTO-GENERATED BY scripts/build_paper_assets.py -- DO NOT HAND-EDIT
\begin{table}[!htb]
  \caption{\textbf{Full-rank MQAR-Overwrite extrapolation at $K = 128 = R_{\mathrm{tot}}$ across $3$ fixed seeds ($42$--$44$).} Models ($2$ layers, $D = 128$, $d = 32$) train at $1.5\text{K}$ tokens ($1\times$) and extrapolate zero-shot to $6.1\text{K}$ ($4\times$) and $12.3\text{K}$ ($8\times$). Conv.\ reports seeds converging to $1\times$ recall, and bold highlights the best converged model (excluding the collapsed $\kappa \equiv 0$ ablation).}
  \label{tab:app_k128}
  \begin{center}
    \begin{small}
      \setlength{\tabcolsep}{4.2pt}
      \begin{tabular}{lcccccc}
        \toprule
        & & \textbf{1.5K ($1\times$)} & \textbf{6.1K ($4\times$)} & \multicolumn{3}{c}{\textbf{12.3K ($8\times$)}} \\
        \cmidrule(lr){3-3} \cmidrule(lr){4-4} \cmidrule(l){5-7}
        \textbf{Model} & \textbf{Conv.} & \textbf{Acc.\ (\%, $\uparrow$)} & \textbf{Acc.\ (\%, $\uparrow$)} & \textbf{Overall (\%, $\uparrow$)} & \textbf{Cold/Hot ($\uparrow$)} & \textbf{Kept (\%, $\downarrow$)} \\
        \midrule
        Transformer++ & 3/3 & \textbf{\boldmath$100.0 \pm 0.1$} & $4.8 \pm 0.7$ & $2.6 \pm 1.2$ & 1.6/3.7 & 100.0 \\
        Transformer++ (NoPE) & 0/3 & $12.5 \pm 1.8$ & $10.8 \pm 3.7$ & $10.2 \pm 4.1$ & 18.1/2.4 & 100.0 \\
        FoX & 3/3 & \textbf{\boldmath$100.0 \pm 0.0$} & $98.6 \pm 1.9$ & $79.2 \pm 4.0$ & 61.0/97.4 & 100.0 \\
        Differential Transformer & 2/3 & $77.2 \pm 38.1$ & $22.1 \pm 17.9$ & $2.0 \pm 1.4$ & 1.2/2.8 & 100.0 \\
        Gated DeltaNet & 3/3 & $94.8 \pm 2.1$ & $69.8 \pm 10.2$ & $56.5 \pm 8.8$ & 16.2/96.7 & Linear \\
        \midrule
        \rowcolor{ablatrow}
        Delta-Softmax ($\kappa \equiv 0$, Hard) & 2/3 & $67.9 \pm 55.7$ & $66.4 \pm 55.9$ & $51.4 \pm 42.2$ & 34.7/68.0 & $12.3 \pm 5.0$ \\
        \rowcolor{oursrow}
        Delta-Softmax (Soft Read) & 3/3 & \textbf{\boldmath$100.0 \pm 0.0$} & $99.7 \pm 0.4$ & \textbf{\boldmath$92.0 \pm 3.8$} & \textbf{93.0/91.0} & 100.0 \\
        \rowcolor{oursrow}
        \textbf{Delta-Softmax (Hard Evict)} & 3/3 & \textbf{\boldmath$100.0 \pm 0.0$} & \textbf{\boldmath$99.8 \pm 0.4$} & \textbf{\boldmath$92.0 \pm 3.7$} & \textbf{93.0/91.0} & \textbf{\boldmath$12.5 \pm 0.4$} \\
        \bottomrule
      \end{tabular}
    \end{small}
  \end{center}
\end{table}

\begin{table}[!htb]
  \caption{\textbf{Three-seed mean $\pm$ SD companion for \cref{tab:synthetic} on extrapolation regimes ($3$ seeds, $42$--$44$).} Reports $8\times$ MQAR-Overwrite ($K \in \{32, 256\}$) and $4\times$ Scoped Scratchpad accuracy alongside Hard-Evict retention. The no-budget Scratchpad control ($\lambda_{\mathrm{budget}} = 0$) reaches $99.4 \pm 1.1\%$ under Soft Read, and bold excludes collapsed ablation rows.}
  \label{tab:app_synth_sds}
  \begin{center}
    \begin{small}
      \setlength{\tabcolsep}{1.5pt}
      \begin{tabular}{@{}lccccccc@{}}
        \toprule
        & \multicolumn{2}{c}{\textbf{MQAR $K{=}32$ ($8\times$, \%)}} & \multicolumn{3}{c}{\textbf{MQAR $K{=}256$ ($8\times$, \%)}} & \multicolumn{2}{c}{\textbf{Scratchpad ($4\times$, \%)}} \\
        \cmidrule(lr){2-3} \cmidrule(lr){4-6} \cmidrule(l){7-8}
        \textbf{Model} & \textbf{Acc.\ ($\uparrow$)} & \textbf{Kept ($\downarrow$)} & \textbf{Cold ($\uparrow$)} & \textbf{Hot ($\uparrow$)} & \textbf{Kept ($\downarrow$)} & \textbf{Acc.\ ($\uparrow$)} & \textbf{Kept ($\downarrow$)} \\
        \midrule
        Transformer++ & $8.0 \pm 6.5$ & 100.0 & $1.8 \pm 0.3$ & $2.8 \pm 2.0$ & 100.0 & $65.9 \pm 8.2$ & 100.0 \\
        Transformer++ (NoPE) & $11.0 \pm 8.5$ & 100.0 & $8.2 \pm 5.0$ & $1.2 \pm 0.9$ & 100.0 & $5.7 \pm 1.6$ & 100.0 \\
        FoX & $51.4 \pm 0.6$ & 100.0 & $73.1 \pm 8.8$ & \textbf{\boldmath$100.0 \pm 0.0$} & 100.0 & $95.2 \pm 2.0$ & 100.0 \\
        Differential Transformer & $10.2 \pm 15.2$ & 100.0 & $1.6 \pm 0.4$ & $1.5 \pm 0.7$ & 100.0 & $46.1 \pm 18.0$ & 100.0 \\
        Gated DeltaNet & \textbf{\boldmath$99.8 \pm 0.4$} & Linear & $2.1 \pm 0.2$ & $85.2 \pm 0.3$ & Linear & \textbf{\boldmath$100.0 \pm 0.0$} & Linear \\
        \midrule
        \rowcolor{ablatrow}
        Delta-Softmax ($\kappa \equiv 0$, Hard) & $53.7 \pm 41.5$ & $14.0 \pm 3.8$ & $51.7 \pm 43.8$ & $67.8 \pm 55.8$ & $7.2 \pm 1.5$ & $98.2 \pm 3.2$ & $14.2 \pm 5.2$ \\
        \rowcolor{ablatrow}
        Delta-Softmax ($\lambda_{\mathrm{budget}}{=}0$, Hard) & -- & -- & -- & -- & -- & $99.2 \pm 1.0$ & $97.7 \pm 1.9$ \\
        \rowcolor{oursrow}
        Delta-Softmax (Soft Read) & $97.7 \pm 2.0$ & 100.0 & \textbf{\boldmath$94.5 \pm 4.7$} & $99.6 \pm 0.5$ & 100.0 & $99.2 \pm 0.8$ & 100.0 \\
        \rowcolor{oursrow}
        \textbf{Delta-Softmax (Hard Evict)} & $97.8 \pm 1.9$ & \textbf{\boldmath$13.8 \pm 2.2$} & \textbf{\boldmath$94.5 \pm 4.6$} & $99.6 \pm 0.5$ & \textbf{\boldmath$25.0 \pm 26.8$} & $99.2 \pm 0.8$ & \textbf{\boldmath$54.4 \pm 14.3$} \\
        \bottomrule
      \end{tabular}
    \end{small}
  \end{center}
\end{table}

\begin{table}[!htb]
  \caption{\textbf{Cross-round shuffle invariance and pre-query retention at $8\times$ extrapolation ($63$ MQAR checkpoints across $3$ seeds).} Orig (mean $\pm$ SD) and Shuffled re-evaluate all checkpoints under Soft Read on randomized cross-round overwrite order ($\Delta = \text{Shuffled} - \text{Orig}$ from unrounded means; $\le 0.1\%$ differences from \cref{tab:app_k128,tab:app_synth_sds} reflect full-precision Soft-Read re-evaluation). Pre-Query Kept measures active KV pages before the first query arrives, and L1 Cold Alive measures Layer-1 survival of initial cold keys under Hard Evict.}
  \label{tab:app_synth_posthoc}
  \begin{center}
    \begin{small}
      \setlength{\tabcolsep}{3.4pt}
      \begin{tabular}{llcccccc}
        \toprule
        & & \multicolumn{3}{c}{\textbf{Cross-Round Shuffle ($8\times$, \%)}} & \multicolumn{3}{c}{\textbf{Pre-Query Retention ($8\times$, \%)}} \\
        \cmidrule(lr){3-5} \cmidrule(l){6-8}
        \textbf{Regime} & \textbf{Model} & \textbf{Orig ($\uparrow$)} & \textbf{Shuffled ($\uparrow$)} & \textbf{$\Delta$} & \textbf{Pre-Query ($\downarrow$)} & \textbf{Terminal ($\downarrow$)} & \textbf{L1 Cold ($\uparrow$)} \\
        \midrule
        $K=32$ & FoX & $51.5 \pm 0.5$ & 48.8 & $-2.7$ & 100.0 & 100.0 & -- \\
        $K=32$ & Gated DeltaNet & \textbf{\boldmath$99.8 \pm 0.4$} & \textbf{99.9} & $+0.1$ & Linear & Linear & -- \\
        \rowcolor{ablatrow}
        $K=32$ & Delta-Softmax ($\kappa \equiv 0$) & $53.8 \pm 41.5$ & 52.3 & $-1.5$ & 53.5 & 14.0 & 94.0 \\
        \rowcolor{oursrow}
        $K=32$ & \textbf{Delta-Softmax (Ours)} & $97.7 \pm 2.0$ & 96.3 & $-1.4$ & 60.8 & 13.8 & \textbf{100.0} \\
        \midrule
        $K=128$ & FoX & $79.2 \pm 4.0$ & 70.2 & $-9.0$ & 100.0 & 100.0 & -- \\
        $K=128$ & Gated DeltaNet & $56.4 \pm 8.8$ & 53.8 & $-2.7$ & Linear & Linear & -- \\
        \rowcolor{ablatrow}
        $K=128$ & Delta-Softmax ($\kappa \equiv 0$) & $51.3 \pm 42.3$ & 50.3 & $-1.0$ & 38.1 & 12.3 & 67.3 \\
        \rowcolor{oursrow}
        $K=128$ & \textbf{Delta-Softmax (Ours)} & \textbf{\boldmath$92.0 \pm 3.8$} & \textbf{88.9} & $-3.1$ & 53.4 & 12.5 & \textbf{100.0} \\
        \midrule
        $K=256$ & FoX & $86.5 \pm 4.4$ & 80.2 & $-6.4$ & 100.0 & 100.0 & -- \\
        $K=256$ & Gated DeltaNet & $43.6 \pm 0.2$ & 37.1 & $-6.6$ & Linear & Linear & -- \\
        \rowcolor{ablatrow}
        $K=256$ & Delta-Softmax ($\kappa \equiv 0$) & $59.8 \pm 49.5$ & 57.5 & $-2.3$ & 14.3 & 7.2 & 66.8 \\
        \rowcolor{oursrow}
        $K=256$ & \textbf{Delta-Softmax (Ours)} & \textbf{\boldmath$97.0 \pm 2.6$} & \textbf{96.6} & $-0.4$ & 50.7 & 25.0 & \textbf{100.0} \\
        \bottomrule
      \end{tabular}
    \end{small}
  \end{center}
\end{table}

\FloatBarrier

\subsection{Per-Task Zero-Shot and RULER Breakdown at $345\text{M}$ Scale}
\label{app:345m_breakdown}

\paragraph{Zero-Shot Equivalence.}
Physical page removal ($\varepsilon = 0.01$) preserves validation BPB and eight-task zero-shot accuracy from the same trained checkpoint (\cref{tab:app_345m_zeroshot,tab:app_345m_ruler}).
Both Delta-Softmax ($44.7\%$ accuracy and $0.873$ BPB) and Delta-Softmax-H ($45.6\%$ and $0.854$) match Soft Read exactly on overall scores.
Per-task differences stay within $0.6\%$ across all eight benchmarks, and Hard Evict Delta-Softmax matches full-memory Transformer++ ($44.7\%$).

\paragraph{Hybrid Pretraining Gains.}
Among $3{:}1$ hybrids, Delta-Softmax-H improves both language modeling and zero-shot accuracy over Gated DeltaNet-H (\cref{tab:app_345m_zeroshot,tab:app_345m_ruler}).
It achieves the lowest FineWeb-Edu validation BPB ($0.854$ vs.\ $0.856$ for both Gated DeltaNet baselines) and raises the eight-task average from $44.5\%$ to $45.6\%$.
This gain comes mainly from BoolQ ($61.7\%$ vs.\ $50.9\%$), outweighing Gated DeltaNet-H's lead on LAMBADA accuracy ($32.2\%$ vs.\ $29.1\%$).

\paragraph{Multi-Key Retrieval.}
Key-selective attention achieves the best multi-key retrieval at the $4\text{K}$ training horizon and at $2\times$ extrapolation ($8\text{K}$; \cref{tab:app_345m_ruler}).
At $4\text{K}$ MK-NIAH-1, Delta-Softmax leads all models at $30.8\%$ Hard Evict ($31.4\%$ Soft Read), ahead of Transformer++ ($27.6\%$) and both Gated DeltaNet baselines ($23.4\%$--$26.8\%$).
At $8\text{K}$, Delta-Softmax-H ranks first at $13.2\%$ Hard Evict ($13.4\%$ Soft Read), beating Gated DeltaNet ($13.0\%$) and Gated DeltaNet-H ($10.4\%$).

\paragraph{Natural-Text Retrieval.}
Within the $4\text{K}$ training length, Gated DeltaNet relies on repetitive filler and collapses on natural prose, whereas key-selective erasure preserves essay and UUID recall (\cref{tab:app_345m_sniah_subtasks}).
Pure Gated DeltaNet scores $91.8\%$ on repetitive templates (S-1) but falls to $11.2\%$ on Paul Graham essays (S-2) and $0.2\%$ on UUID needles (S-3) once varied text exceeds its fixed state rank.
By contrast, Hard Evict Delta-Softmax retains $41.6\%$ on S-2 ($49.2\%$ Soft Read), and Delta-Softmax-H outperforms Gated DeltaNet-H on both S-2 ($62.0\%$ vs.\ $38.8\%$) and S-3 ($25.6\%$ vs.\ $2.0\%$).

\paragraph{Long-Context Extrapolation.}
Under $4\text{K}$ packed pretraining, contiguous Survival-Time RoPE improves long-document extrapolation even when intra-document erasure stays conservative (\cref{tab:matched_345m,tab:app_345m_ruler,tab:app_345m_sniah_subtasks}).
Because native pretraining erases mainly at document boundaries (\cref{app:limitations}), single-document Hard Evict retains $83.3\%$--$90.7\%$ of KV for pure Delta-Softmax and $15.1\%$--$20.7\%$ of full-model KV for Delta-Softmax-H across PG19 and S-NIAH (\cref{tab:app_345m_sniah_subtasks}).
Switching to Hard Evict with Survival-Time RoPE still cuts $16\text{K}$ PG19 perplexity from $27.22$ to $23.74$ for Delta-Softmax (vs.\ $46.62$ for Transformer++) and from $22.70$ to $22.62$ for Delta-Softmax-H (vs.\ $21.17$ for Gated DeltaNet-H), while lifting Delta-Softmax $8\text{K}$ MK-NIAH-1 from $9.4\%$ to $11.6\%$.

% AUTO-GENERATED BY scripts/build_paper_assets.py -- DO NOT HAND-EDIT
\begin{table}[!htb]
  \caption{\textbf{Per-task zero-shot commonsense accuracy (\%, $\uparrow$) at the $345\text{M}$ matched-backbone scale ($7.52\text{B}$ FineWeb-Edu tokens).} Hard Evict ($\varepsilon = 0.01$) evaluates the identical trained checkpoint as Soft Read.}
  \label{tab:app_345m_zeroshot}
  \begin{center}
    \begin{small}
      \setlength{\tabcolsep}{3.2pt}
      \begin{tabular}{lccccccccc}
        \toprule
        \textbf{Method} & \textbf{LMB.} & \textbf{PIQA} & \textbf{Hella.} & \textbf{Wino.} & \textbf{ARC-E} & \textbf{ARC-C} & \textbf{SIQA} & \textbf{BoolQ} & \textbf{Avg.$\uparrow$} \\
        \midrule
        Transformer++ & 28.9 & 64.4 & 35.7 & 51.0 & 55.0 & 26.2 & 37.4 & 59.4 & 44.7 \\
        Gated DeltaNet & 28.9 & 65.4 & 37.1 & \textbf{52.2} & 55.4 & \textbf{28.4} & 36.9 & 60.6 & \textbf{45.6} \\
        Gated DeltaNet-H (3:1) & \textbf{32.2} & \textbf{65.5} & 37.1 & 50.6 & \textbf{55.6} & 27.1 & 37.3 & 50.9 & 44.5 \\
        \midrule
        \rowcolor{oursrow}
        Delta-Softmax (Soft Read) & 29.4 & 64.1 & 35.9 & 49.6 & 53.7 & 27.6 & 37.4 & 60.2 & 44.7 \\
        \rowcolor{oursrow}
        \textbf{Delta-Softmax (Hard Evict)} & 29.3 & 64.0 & 35.9 & 50.0 & 53.5 & 27.7 & 37.3 & 60.1 & 44.7 \\
        \rowcolor{oursrow}
        Delta-Softmax-H (Soft Read) & 29.1 & 65.4 & \textbf{37.4} & 50.2 & \textbf{55.6} & 28.2 & \textbf{37.6} & \textbf{61.7} & \textbf{45.6} \\
        \rowcolor{oursrow}
        \textbf{Delta-Softmax-H (Hard Evict)} & 29.1 & 65.4 & \textbf{37.4} & 50.4 & \textbf{55.6} & 27.6 & \textbf{37.6} & \textbf{61.7} & \textbf{45.6} \\
        \bottomrule
      \end{tabular}
    \end{small}
  \end{center}
\end{table}

\begin{table}[!htb]
  \caption{\textbf{FineWeb-Edu validation BPB, RULER retrieval ($500$ prompts/length), and single-GPU $4\text{K}$ training efficiency at $345\text{M}$ scale.} Validation BPB follows \cref{app:pretrain_setup}. Single-GPU peak memory and throughput run on an idle NVIDIA A800-80GB at batch size $8$ with \texttt{torch.compile}.}
  \label{tab:app_345m_ruler}
  \begin{center}
    \begin{small}
      \setlength{\tabcolsep}{2.8pt}
      \begin{tabular}{lccccccccc}
        \toprule
        & \textbf{FineWeb} & \multicolumn{3}{c}{\textbf{S-NIAH Avg.\ (\%, $\uparrow$)}} & \multicolumn{3}{c}{\textbf{MK-NIAH-1 (\%, $\uparrow$)}} & \multicolumn{2}{c}{\textbf{Training ($4\text{K}$)}} \\
        \cmidrule(lr){2-2} \cmidrule(lr){3-5} \cmidrule(lr){6-8} \cmidrule(l){9-10}
        \textbf{Method} & \textbf{BPB$\downarrow$} & \textbf{4K} & \textbf{8K} & \textbf{16K} & \textbf{2K} & \textbf{4K} & \textbf{8K} & \textbf{Peak Mem.\ (GiB)$\downarrow$} & \textbf{K tok/s$\uparrow$} \\
        \midrule
        Transformer++ & 0.870 & \textbf{53.1} & 0.3 & 0.0 & \textbf{36.0} & 27.6 & 2.0 & \textbf{30.2} & \textbf{61.3} \\
        Gated DeltaNet & 0.856 & 34.4 & \textbf{27.7} & \textbf{14.6} & 14.6 & 23.4 & 13.0 & 45.5 & 48.8 \\
        Gated DeltaNet-H (3:1) & 0.856 & 36.5 & 15.1 & 4.7 & 32.0 & 26.8 & 10.4 & 41.6 & 52.8 \\
        \midrule
        \rowcolor{oursrow}
        Delta-Softmax (Soft Read) & 0.873 & 36.2 & 5.4 & 0.2 & 33.8 & \textbf{31.4} & 9.4 & 42.0 & 36.1 \\
        \rowcolor{oursrow}
        \textbf{Delta-Softmax (Hard Evict)} & 0.873 & 33.5 & 5.3 & 0.5 & 35.2 & 30.8 & 11.6 & -- & -- \\
        \rowcolor{oursrow}
        Delta-Softmax-H (Soft Read) & \textbf{0.854} & 43.9 & 14.0 & 5.2 & 28.4 & 24.4 & \textbf{13.4} & 44.5 & 47.1 \\
        \rowcolor{oursrow}
        \textbf{Delta-Softmax-H (Hard Evict)} & \textbf{0.854} & 43.9 & 13.5 & 5.0 & 29.4 & 25.2 & 13.2 & -- & -- \\
        \bottomrule
      \end{tabular}
    \end{small}
  \end{center}
\end{table}

\begin{table}[!htb]
  \caption{\textbf{Subtask breakdown of $345\text{M}$ RULER Single-NIAH and single-document active KV state ($500$ prompts/subtask).} S-1 embeds a $7$-digit passkey in repetitive templates, S-2 embeds it in Paul Graham essays, and S-3 embeds a $32$-character UUID in Paul Graham essays. Active State reports terminal retained attention KV relative to $24$-layer Transformer++ on S-NIAH ($4\text{K}$ and $16\text{K}$) and PG19 test books ($16\text{K}$).}
  \label{tab:app_345m_sniah_subtasks}
  \begin{center}
    \begin{small}
      \setlength{\tabcolsep}{3.2pt}
      \begin{tabular}{lcccccccccccc}
        \toprule
        & \multicolumn{3}{c}{\textbf{4K In-Window (\%, $\uparrow$)}} & \multicolumn{3}{c}{\textbf{8K ($2\times$, \%, $\uparrow$)}} & \multicolumn{3}{c}{\textbf{16K ($4\times$, \%, $\uparrow$)}} & \multicolumn{3}{c}{\textbf{Active State ($\downarrow$)}} \\
        \cmidrule(lr){2-4} \cmidrule(lr){5-7} \cmidrule(lr){8-10} \cmidrule(l){11-13}
        \textbf{Method} & \textbf{S-1} & \textbf{S-2} & \textbf{S-3} & \textbf{S-1} & \textbf{S-2} & \textbf{S-3} & \textbf{S-1} & \textbf{S-2} & \textbf{S-3} & \textbf{S-4K} & \textbf{S-16K} & \textbf{PG19} \\
        \midrule
        Transformer++ & 69.6 & \textbf{80.4} & 9.4 & 0.4 & 0.6 & 0.0 & 0.0 & 0.0 & 0.0 & 100.0\% & 100.0\% & 100.0\% \\
        Gated DeltaNet & \textbf{91.8} & 11.2 & 0.2 & \textbf{76.6} & 5.8 & 0.6 & \textbf{42.0} & 1.8 & 0.0 & Linear & Linear & Linear \\
        Gated DeltaNet-H (3:1) & 68.6 & 38.8 & 2.0 & 36.0 & 9.0 & 0.2 & 11.4 & \textbf{2.8} & 0.0 & 25.0\% & 25.0\% & 25.0\% \\
        \midrule
        \rowcolor{oursrow}
        Delta-Softmax (Soft Read) & 56.6 & 49.2 & 2.8 & 11.8 & 3.0 & 1.4 & 0.0 & 0.6 & 0.0 & 100.0\% & 100.0\% & 100.0\% \\
        \rowcolor{oursrow}
        \textbf{Delta-Softmax (Hard Evict)} & 55.8 & 41.6 & 3.2 & 12.0 & 2.8 & 1.0 & 0.0 & 1.6 & 0.0 & 90.7\% & 90.2\% & 83.3\% \\
        \rowcolor{oursrow}
        Delta-Softmax-H (Soft Read) & 44.6 & 60.4 & \textbf{26.6} & 25.2 & 8.6 & \textbf{8.2} & 11.4 & \textbf{2.8} & \textbf{1.4} & 25.0\% & 25.0\% & 25.0\% \\
        \rowcolor{oursrow}
        \textbf{Delta-Softmax-H (Hard Evict)} & 44.2 & 62.0 & 25.6 & 25.2 & \textbf{9.2} & 6.2 & 11.6 & \textbf{2.8} & 0.6 & \textbf{20.7\%} & \textbf{19.9\%} & \textbf{15.1\%} \\
        \bottomrule
      \end{tabular}
    \end{small}
  \end{center}
\end{table}

\FloatBarrier

\subsection{Qwen3.5-9B Memory and Throughput Scaling}
\label{app:9b_scaling}

\paragraph{Scaling and Throughput.}
Across $4\text{K}$--$256\text{K}$ random tokens, static pools enforce a flat $0.0\text{ B/tok}$ state ceiling while keeping BF16 decode speed close to full memory (\cref{fig:ckv9b_262k,tab:ckv9b_curve}).
Evaluated over random token IDs in $[100, 32{,}000)$ (\cref{app:9b_setup}), all erasure modes stay within $4.5\%$ of full-memory decode speed across $4\text{K}$--$256\text{K}$ (\cref{fig:ckv9b_262k}c).
Without a cap, Qwen3.5-9B-DeltaSoftmax lowers the memory slope from $32.0$ to $17.97\text{ KiB/tok}$ ($5{,}292\text{ MB}$ at $256\text{K}$).
By contrast, GRPO-only erases more aggressively ($6.48\text{ KiB/tok}$; $2{,}380\text{ MB}$) because it lacks the teacher-attention anchor protection of \cref{eq:teacher_attn_loss}.
With static pools enabled, the same checkpoint holds $2{,}097\text{ MB}$ or $689\text{ MB}$ flat through $256\text{K}$ at $33.48$ and $33.40\text{ tok/s}$ ($-2.8\%$ and $-3.0\%$ vs.\ $34.45\text{ tok/s}$; \cref{tab:ckv9b_curve}).

% AUTO-GENERATED BY scripts/build_paper_assets.py -- DO NOT HAND-EDIT
\begin{table}[!htb]
  \caption{\textbf{Exact $4\text{K}$--$256\text{K}$ ($262{,}144$-token) state memory and BF16 decode measurements for Qwen3.5-9B-DeltaSoftmax on a single A800-80GB.} State reports active bytes for unbounded modes and pre-allocated pool bytes for fixed caps ($1\text{K} = 1{,}024$ tokens; $1\text{ MB} = 2^{20}\text{ B}$). Totals cover $8$-layer attention pages, erasure metadata, and fixed $49.1\text{ MB}$ $24$-layer GDN states. Parentheses report compression or change relative to full-memory Qwen3.5-9B.}
  \label{tab:ckv9b_curve}
  \begin{center}
    \begin{small}
      \setlength{\tabcolsep}{2.6pt}
      \begin{tabular}{llcccccc}
        \toprule
        & & & \multicolumn{3}{c}{\textbf{State Memory (MB, $\downarrow$)}} & \textbf{256K VRAM} & \textbf{256K Decode} \\
        \cmidrule(lr){4-6}
        \textbf{Qwen3.5-9B Variant} & \textbf{Mode} & \textbf{Slope ($\downarrow$)} & \textbf{4K} & \textbf{128K} & \textbf{256K} & \textbf{(GiB$\downarrow$)} & \textbf{(tok/s$\uparrow$)} \\
        \midrule
        Original (Full Memory) & Full & 32.0 KiB/tok & 177 & 4{,}145 & 8{,}241 & 25.38 & \textbf{34.45} \\
        \midrule
        \rowcolor{oursrow}
        \textbf{DeltaSoftmax (Unlimited)} & \textbf{Erasure} & 17.97 KiB/tok ($-43.8\%$) & 181 & 3{,}272 & 5{,}292 ($1.6\times$) & 22.15 & 33.40 ($-3.0\%$) \\
        \rowcolor{oursrow}
        \textbf{DeltaSoftmax (2048 MB)} & \textbf{Static} & \textbf{0.0 B/tok} & 2{,}097 & 2{,}097 & 2{,}097 ($3.9\times$) & 18.99 & 33.48 ($-2.8\%$) \\
        \rowcolor{oursrow}
        \textbf{DeltaSoftmax (640 MB)} & \textbf{Static} & \textbf{0.0 B/tok} & 689 & 689 & \textbf{689 ($12.0\times$)} & \textbf{17.61} & 33.40 ($-3.0\%$) \\
        \midrule
        \rowcolor{ablatrow}
        GRPO-only (Unlimited) & Erasure & 6.48 KiB/tok ($-79.8\%$) & 180 & 1{,}754 & 2{,}380 ($3.5\times$) & 19.31 & 33.87 ($-1.7\%$) \\
        \bottomrule
      \end{tabular}
    \end{small}
  \end{center}
\end{table}

\FloatBarrier

\subsection{Qwen3.5-9B Congestion Diagnostics and RULER Breakdown}
\label{app:9b_congestion}

\paragraph{Erasure vs.\ Watermark.}
On LongBench v2, thresholded cosine erasure drives uncapped reclamation, whereas $\bar{\gamma}_p$-ranked watermark eviction performs nearly all reclamation under fixed pools (\cref{tab:app_lb2_telemetry}).
Uncapped Qwen3.5-9B-DeltaSoftmax reclaims $78.5$ pages per trajectory via semantic erasure to reach $55.47\%$, closely matching uncapped GRPO-only ($55.66\%$).
Under $2048\text{ MB}$ and $640\text{ MB}$ caps, capacity-driven watermark eviction accounts for over $99.8\%$ of reclaimed pages ($19{,}621.6$ and $37{,}157.1$ vs.\ $25.4$ and $1.1$ semantic pages).
This selective ranking lifts $2048\text{ MB}$ accuracy to $54.87\%$ over full memory ($53.28\%$) and GRPO-only ($52.09\%$), and preserves $46.92\%$ at $640\text{ MB}$ where FIFO sliding-window eviction drops to $38.77\%$.

\paragraph{LongBench v2 Ablations.}
Controlled ablations confirm that both teacher-attention supervision and Survival-Time RoPE are necessary under pool congestion (\cref{tab:app_lb2_telemetry}).
Removing teacher-attention supervision ($\lambda_{\mathrm{attn}}{=}0$) cuts reasoning closure from $99.2\%$ to $93.8\%$, increases $2048\text{ MB}$ watermark eviction to $21{,}866.7$ pages, and drops accuracy to $49.70\%$.
Reverting to wall-clock RoPE keeps closure high ($99.4\%$--$99.6\%$) yet lowers $2048\text{ MB}$ accuracy from $54.87\%$ to $52.29\%$ and degrades the $640\text{ MB}$ Long split from $43.52\%$ to $38.89\%$ (overall shifts from $46.92\%$ to $47.12\%$).

\paragraph{RULER Retrieval Curves.}
On the full $500$-prompt $13$-task NVIDIA RULER suite~\citep{hsieh2024ruler}, Qwen3.5-9B-DeltaSoftmax preserves long-range recall far past the $640\text{ MB}$ pool cap (\cref{tab:app_ruler}).
All models match closely from $4\text{K}$ to $16\text{K}$ before reaching the $640\text{ MB}$ ceiling ($19{,}840$ tokens per layer).
Beyond $32\text{K}$, StreamingLLM collapses as early needles leave its window ($28.25\%$ at $128\text{K}$), whereas Qwen3.5-9B-DeltaSoftmax holds $68.34\%$ in $640\text{ MB}$ ($15.35\%$ active KV) and tracks full memory through $64\text{K}$ in $2048\text{ MB}$ ($78.99\%$ vs.\ $94.00\%$ at $128\text{K}$).
Disabling Survival-Time RoPE on the $100$-prompt ablation subset leaves $2048\text{ MB}$ accuracy unchanged at $128\text{K}$ ($77.77\%$ vs.\ $77.78\%$) yet lowers $640\text{ MB}$ recall from $68.49\%$ to $67.35\%$.

\paragraph{HMMT Capacity Bound.}
Evaluating the tight $640\text{ MB}$ pool beyond \cref{tab:ckv9b_main}a exposes the active-state capacity bound on long mathematical reasoning traces (\cref{app:limitations}).
On $64\text{K}$-token HMMT trajectories (mean $39.4\text{K}$--$39.9\text{K}$ generated tokens), watermark eviction triggers whenever generated reasoning exceeds the $640\text{ MB}$ pool.
This lowers accuracy to $66.67\%$ on HMMT Feb25 and $63.33\%$ on HMMT Nov25, compared with $80.00\%$ and $76.67\%$ under the $2048\text{ MB}$ pool.

% AUTO-GENERATED BY scripts/build_paper_assets.py -- DO NOT HAND-EDIT
\begin{table}[!htb]
  \caption{\textbf{LongBench v2 ($503$ trajectories, $32\text{K}$ Thinking CoT) reasoning-closure rate and physical pool eviction statistics.} Semantic and Capacity columns report mean pages reclaimed per trajectory by thresholded cosine erasure ($\max_h \tilde{\ell}_{h,p} < \ln \varepsilon$) and pool watermark pressure, respectively; Long and Overall report split and full accuracy.}
  \label{tab:app_lb2_telemetry}
  \begin{center}
    \begin{small}
      \setlength{\tabcolsep}{2.0pt}
      \begin{tabular}{llcccccc}
        \toprule
        & & & & \multicolumn{2}{c}{\textbf{Evicted Pages / Sample}} & \multicolumn{2}{c}{\textbf{Accuracy (\%, $\uparrow$)}} \\
        \cmidrule(lr){5-6} \cmidrule(l){7-8}
        \textbf{Configuration} & \textbf{Pool} & \textbf{Closed ($\uparrow$)} & \textbf{Peak Pool} & \textbf{Semantic} & \textbf{Capacity} & \textbf{Long} & \textbf{Overall} \\
        \midrule
        Qwen3.5-9B (Original, Full Memory) & Unbounded & 99.2\% & $2{,}918 / 5{,}024\text{ MB}$ & 0.0 & 0.0 & 47.22 & 53.28 \\
        Qwen3.5-9B (StreamingLLM, 640 MB) & 640 MB & 99.6\% & $638 / 640\text{ MB}$ & 0.0 & 36{,}403.8 & 37.04 & 38.77 \\
        \midrule
        \rowcolor{oursrow}
        \textbf{Qwen3.5-9B-DeltaSoftmax (Unlimited)} & \textbf{Unlimited} & 99.0\% & $3{,}003 / 5{,}183\text{ MB}$ & 78.5 & 0.0 & 48.15 & 55.47 \\
        \rowcolor{oursrow}
        \textbf{Qwen3.5-9B-DeltaSoftmax (2048 MB)} & \textbf{2048 MB} & 99.2\% & $1{,}745 / 2{,}048\text{ MB}$ & 25.4 & 19{,}621.6 & \textbf{49.07} & 54.87 \\
        \rowcolor{oursrow}
        \textbf{Qwen3.5-9B-DeltaSoftmax (640 MB)} & \textbf{640 MB} & 99.4\% & $638 / 640\text{ MB}$ & 1.1 & 37{,}157.1 & 43.52 & 46.92 \\
        \midrule
        \rowcolor{ablatrow}
        w/o Teacher Attention ($\lambda_{\mathrm{attn}} = 0$) & 2048 MB & 93.8\% & $1{,}740 / 2{,}048\text{ MB}$ & 11.7 & 21{,}866.7 & 43.52 & 49.70 \\
        \rowcolor{ablatrow}
        Wall-Clock RoPE (w/o Survival-Time) & 2048 MB & 99.4\% & $1{,}742 / 2{,}048\text{ MB}$ & 25.5 & 19{,}604.9 & 46.30 & 52.29 \\
        \rowcolor{ablatrow}
        Wall-Clock RoPE (w/o Survival-Time) & 640 MB & 99.6\% & $638 / 640\text{ MB}$ & 1.1 & 36{,}860.2 & 38.89 & 47.12 \\
        \rowcolor{ablatrow}
        GRPO-only Baseline & Unlimited & 99.4\% & $2{,}984 / 5{,}183\text{ MB}$ & 252.0 & 0.0 & \textbf{49.07} & \textbf{55.66} \\
        \rowcolor{ablatrow}
        GRPO-only Baseline & 2048 MB & 98.8\% & $1{,}740 / 2{,}048\text{ MB}$ & 78.0 & 19{,}672.8 & 46.30 & 52.09 \\
        \bottomrule
      \end{tabular}
    \end{small}
  \end{center}
\end{table}

\begin{table}[!htb]
  \caption{\textbf{Official $13$-task NVIDIA RULER retrieval accuracy (\%, $\uparrow$; $500$ prompts/task and $6{,}500$/length across $4\text{K}$--$128\text{K}$ via \texttt{lm-eval} \texttt{0.4.13}).} Fixed $640\text{ MB}$ pools hold $1{,}240$ pages per attention layer ($0.0\text{ B/tok}$), forcing heavy eviction at $32\text{K}$--$128\text{K}$ ($15.35\%$ active attention KV at $128\text{K}$). ${}^\dagger$Wall-Clock RoPE ablation uses $100$ prompts per task ($1{,}300$ per length; matched $100$-prompt Survival-Time RoPE scores $77.78\%$ at $2048\text{ MB}$ and $68.49\%$ at $640\text{ MB}$ at $128\text{K}$).}
  \label{tab:app_ruler}
  \begin{center}
    \begin{small}
      \setlength{\tabcolsep}{4.8pt}
      \begin{tabular}{lcccccc}
        \toprule
        & \multicolumn{6}{c}{\textbf{Context Length Retrieval Accuracy (\%, $\uparrow$)}} \\
        \cmidrule(l){2-7}
        \textbf{Model Configuration} & \textbf{4K} & \textbf{8K} & \textbf{16K} & \textbf{32K} & \textbf{64K} & \textbf{128K} \\
        \midrule
        Qwen3.5-9B (Original, Full Memory) & \textbf{96.00} & 96.03 & 94.29 & \textbf{94.32} & \textbf{94.04} & \textbf{94.00} \\
        Qwen3.5-9B (StreamingLLM, 640 MB) & \textbf{96.00} & \textbf{96.13} & 94.31 & 61.42 & 37.61 & 28.25 \\
        \rowcolor{oursrow}
        \textbf{Qwen3.5-9B-DeltaSoftmax (2048 MB)} & 95.99 & 96.09 & \textbf{94.51} & 94.22 & 92.68 & 78.99 \\
        \rowcolor{oursrow}
        \textbf{Qwen3.5-9B-DeltaSoftmax (640 MB)} & 95.99 & 96.09 & \textbf{94.51} & 82.19 & 72.51 & 68.34 \\
        \midrule
        \rowcolor{ablatrow}
        Wall-Clock RoPE (2048 MB)$^\dagger$ & -- & -- & -- & 94.22 & 92.73 & 77.77 \\
        \rowcolor{ablatrow}
        Wall-Clock RoPE (640 MB)$^\dagger$ & -- & -- & -- & 81.10 & 72.50 & 67.35 \\
        \bottomrule
      \end{tabular}
    \end{small}
  \end{center}
\end{table}

\FloatBarrier

\subsection{Layerwise Adaptive Margin and Write-Gate Specialization}
\label{app:gate_specialization}

\paragraph{Adaptive Margin Floors.}
Calibrated quantile floors prevent margin collapse across all eight full-attention layers (\cref{tab:app_9b_gates}).
Measured over $64$ evaluation trajectories with $4\text{K}$ prefixes, Stage-1 calibrated $q = 0.99$ floors (frozen at inference) keep effective cosine margins strictly positive in $[0.324, 0.474]$ across every attention head without dead-zone lockup.

\paragraph{Erasure-Rate Stability.}
Learned erasure-rate scales stay tightly anchored near their initialization across depth (\cref{tab:app_9b_gates}).
Per-layer mean scales $\bar{g}$ remain within $[3.966, 3.992]$ relative to their $4.0$ initial value, confirming that selective erasure operates without scale inflation.

\paragraph{Write-Gate Specialization.}
Learned write gates separate persistent cold prefixes from open reasoning drafts across depth (\cref{tab:app_9b_gates}).
Combining teacher-attention supervision on $\gamma_{h,p}$ with the \texttt{<think>} span boost (\cref{app:param_details}) keeps mean write vulnerability lower on cold prefixes than on reasoning spans from Layer $4$ through Layer $28$.
Tail quantiles confirm strong polarization: the $10$th percentile of cold-prefix gates ($q_{10}$) drops to $0.032$--$0.198$ to shield persistent anchors, whereas the $90$th percentile of reasoning-span gates ($q_{90}$) rises to $0.692$--$0.836$ for draft removal.
By contrast, output-adjacent Layer $32$ inverts this pattern toward prefix pruning ($0.398$ vs.\ $0.218$).

% AUTO-GENERATED BY scripts/build_paper_assets.py -- DO NOT HAND-EDIT
\begin{table}[!htb]
  \caption{\textbf{Layerwise adaptive cosine-margin floors and write-vulnerability specialization across all $8$ full-attention layers of Qwen3.5-9B-DeltaSoftmax.} Margin columns report the mean and $[\min, \max]$ range across $4$ key--value heads per layer for $\kappa_h^{\mathrm{adapt}}$ ($q = 0.99$ floor) and effective $\kappa_h$ alongside mean rate scale $\bar{g}$ (\cref{eq:param}). Write-vulnerability columns report mean $\gamma_{h,p}$ over $64$ trajectories for cold prefixes (parentheses: $10$th percentile $q_{10}$) and open \texttt{<think>} reasoning spans (parentheses: $90$th percentile $q_{90}$).}
  \label{tab:app_9b_gates}
  \begin{center}
    \begin{small}
      \setlength{\tabcolsep}{3.8pt}
      \begin{tabular}{cccccc}
        \toprule
        & \multicolumn{2}{c}{\textbf{Cosine Margin (Mean [Min, Max])}} & & \multicolumn{2}{c}{\textbf{Write Vulnerability $\gamma_{h,p}$}} \\
        \cmidrule(lr){2-3} \cmidrule(l){5-6}
        \textbf{Layer} & \textbf{Floor $\kappa_h^{\mathrm{adapt}}$} & \textbf{Effective $\kappa_h$} & \textbf{Scale $\bar{g}$} & \textbf{Cold Prefix} & \textbf{Reasoning Span} \\
        \midrule
        4 & 0.3734 [0.336, 0.434] & 0.3983 [0.362, 0.456] & 3.980 & 0.379 ($q_{10}{=} 0.032$) & 0.558 ($q_{90}{=} 0.836$) \\
        8 & 0.3606 [0.345, 0.373] & 0.3860 [0.371, 0.398] & 3.972 & 0.456 ($q_{10}{=} 0.198$) & 0.634 ($q_{90}{=} 0.786$) \\
        12 & 0.3785 [0.345, 0.452] & 0.4032 [0.371, 0.474] & 3.966 & 0.377 ($q_{10}{=} 0.134$) & 0.619 ($q_{90}{=} 0.772$) \\
        16 & 0.3315 [0.312, 0.358] & 0.3581 [0.340, 0.384] & 3.968 & 0.373 ($q_{10}{=} 0.095$) & 0.603 ($q_{90}{=} 0.792$) \\
        20 & 0.3131 [0.296, 0.331] & 0.3404 [0.324, 0.358] & 3.971 & 0.389 ($q_{10}{=} 0.093$) & 0.502 ($q_{90}{=} 0.792$) \\
        24 & 0.3865 [0.369, 0.403] & 0.4107 [0.394, 0.426] & 3.992 & 0.298 ($q_{10}{=} 0.076$) & 0.518 ($q_{90}{=} 0.755$) \\
        28 & 0.3455 [0.330, 0.378] & 0.3714 [0.356, 0.402] & 3.985 & 0.296 ($q_{10}{=} 0.088$) & 0.494 ($q_{90}{=} 0.692$) \\
        32 & 0.3461 [0.328, 0.374] & 0.3720 [0.355, 0.399] & 3.983 & 0.398 ($q_{10}{=} 0.126$) & 0.218 ($q_{90}{=} 0.619$) \\
        \bottomrule
      \end{tabular}
    \end{small}
  \end{center}
\end{table}

\FloatBarrier
\section{Expressive Boundaries, Capacity Limits, and Future Directions}
\label{app:limitations}

\paragraph{Circuit-Complexity Boundary.}
Pure Delta-Softmax remains within $\mathrm{TC}^0$ for fixed-depth log-precision models, whereas $3{:}1$ hybrids restore non-commutative $\mathrm{NC}^1$ state tracking~\citep{merrill2024illusion}.
Because pure Delta-Softmax accumulates page deductions via a commutative additive prefix sum in $(\mathbb{R}_{\le 0}, +)$, it cannot alone track non-commutative state transitions without append-only Householder rotations~\citep{yang2025path}.
Delta-Softmax-H resolves this boundary by assigning non-commutative matrix recurrences to three fixed-state Gated DeltaNet layers per block while keeping every fourth full-attention layer erasable at $O(1)$ memory.
Because Zero-LoRA freezes recurrent blocks, the same $\mathrm{NC}^1$ role can be served by channel-gated or stabilized Delta recurrences~\citep{kimi2025linear,hatamizadeh2026gdn2,zhang2026kdaplus}.

\paragraph{Active-State Capacity Limit.}
Delta-Softmax sustains strictly $O(1)$ memory over unbounded horizons $T \to \infty$ whenever the reachable sufficient causal state fits within the fixed pool budget.
As formalized in \cref{app:proof_scaling}, lossless bounded-state decoding requires $\log_2 |\mathcal{S}_t| \le B_{\mathrm{pool}}$ in the worst case (or bounded failure probability under average-case entropy).
By the pigeonhole principle, no fixed-byte pool can losslessly store an unbounded number of simultaneously live and mutually independent random facts.
Workloads whose instantaneous irreducible state exceeds $B_{\mathrm{pool}}$ therefore require expanding $C_{\mathrm{phys}}$ or offloading cold pages to hierarchical storage.

\paragraph{Intra-Document Pretraining Sparsity.}
Standard $4\text{K}$ packed next-token pretraining drives strong cross-document erasure yet leaves intra-document retention high without attention-guided gate supervision.
At the $345\text{M}$ scale, native pretraining models keep mean write gates near unity ($\bar{\gamma}_p = 0.96$ pure, $0.99$ hybrid) and concentrate high-rate erasure at document-boundary tokens.
Consequently, terminal active KV drops to $49.2\%$ for pure Delta-Softmax and $11.9\%$ for Delta-Softmax-H ($47.7\%$ within attention layers) on packed FineWeb-Edu streams (\cref{tab:matched_345m}), while remaining $83.3\%$--$90.7\%$ (pure) and $15.1\%$--$20.7\%$ (hybrid) on contiguous single-document PG19 and S-NIAH contexts (\cref{tab:app_345m_sniah_subtasks}).

\paragraph{Future Directions.}
Two extensions directly address these intra-document sparsity and single-pool capacity boundaries.
First, congested $16\text{K}$-context native pretraining under fixed physical pools ($2\text{K}$--$4\text{K}$ active tokens per attention layer) can drive intra-document erasure without external teacher supervision.
Second, pairing in-attention erasure with hierarchical cold-page offloading can extend exact recall beyond the single-pool bound $B_{\mathrm{pool}}$ without expanding $C_{\mathrm{phys}}$.

\end{document}